\documentclass[10pt,twocolumn,letterpaper]{article}
\usepackage[T1]{fontenc}
\usepackage[pagenumbers]{ifroboeval}

\usepackage{graphicx}
\usepackage{booktabs}
\usepackage{xcolor}
\usepackage{colortbl}
\usepackage{amsmath}

\usepackage{amssymb,tabularx,array}
\definecolor{linkblue}{rgb}{0.21,0.49,0.74}
\usepackage[breaklinks,colorlinks,allcolors=linkblue]{hyperref}
\title{IFRoboEval: Compositional Evaluation of Fine-Grained Instruction Following in Robotic Manipulation}
\author{%
  Xinzhu Dong\textsuperscript{1,2}\quad Xin Zhou\textsuperscript{1}\quad Zhaoyang Shi\textsuperscript{1,2}\quad Siting Li\textsuperscript{2}\quad Wuxuan Gong\textsuperscript{1}\\[2pt]
  Miao Jin\textsuperscript{1,2}\quad Chen Wei\textsuperscript{1}\quad Xiaobo Liu\textsuperscript{3,1}\quad Pengbo Wang\textsuperscript{2}\quad Weiran Xu\textsuperscript{2}\quad Sheng GAO\textsuperscript{2}\\[6pt]
  {\normalsize \textsuperscript{1}ZigLeap Inc.\quad \textsuperscript{2}Beijing University of Posts and Telecommunications}\\
  {\normalsize \textsuperscript{3}Beijing University of Technology}%
}
\hypersetup{pdftitle={IFRoboEval: Compositional Evaluation of Fine-Grained Instruction Following in Robotic Manipulation},pdfauthor={Xinzhu Dong, Xin Zhou, Zhaoyang Shi, Siting Li, Wuxuan Gong, Miao Jin, Chen Wei, Xiaobo Liu, Pengbo Wang, Weiran Xu, Sheng GAO}}
\begin{document}
\maketitle
\begin{abstract}
Existing robot manipulation benchmarks primarily measure performance through success on predefined tasks, making it difficult to assess whether policies follow specific user requirements, particularly when multiple or conditional requirements are involved. 
We introduce IFRoboEval, a framework for evaluating fine-grained instruction following in robot manipulation. It organizes common user requirements into four categories---target selection, terminal state, event ordering, and process behavior---and organizes evaluation along three dimensions: individual requirements, simultaneous satisfaction, and conditional composition. 
To construct evaluation data at scale, we propose a task-generic synthesis pipeline that discovers applicable requirements from existing tasks and scenes, and generates requirement-augmented task candidates, natural-language instructions, necessary scene variants, and automatic evaluation configurations.
By reusing shared requirement definitions and evaluators, the method can support new task collections and simulation benchmarks through interface adaptation. Applied to 40 LIBERO tasks, the pipeline generates nearly 1,700 candidates and yields 416 unique evaluation tasks. 
Experiments on six robot policies show that Full Instruction Success is substantially lower than base Task Success, with particular difficulty in satisfying multiple requirements and following conditional instructions. These results reveal a clear gap between task completion and reliable instruction following in current robot policies.
\end{abstract}
    
\section{Introduction}
\label{sec:introduction}

Robotic manipulation has long been central to embodied intelligence, and recent Vision-Language-Action (VLA) models have made substantial progress in multi-task manipulation, language-conditioned control, and generalization across scenes~\cite{brohan2023rt2,kim2024openvla,black2024pi0,black2025pi05,nvidia2025grootn1}. 
A useful robot that operates in the real world, however, must do more than reach a nominal task goal. 
It must understand human intent, follow requirements expressed at different levels of detail, and complete tasks in ways that users consider acceptable. 
Robot evaluation should therefore examine not only whether a task is completed, but also whether it is completed in accordance with the full instruction.

The same base task often admits multiple valid executions. When placing a bowl in a tray, a user may specify the bowl on the left, request placement at the center of the tray, or require a nearby cup to remain unmoved. Users may also prescribe the order of multiple subgoals or require a drawer, appliance, or other object to remain in a particular state after completion. Such requirements may further depend on scene conditions: after storing an object, for example, the robot may be asked to leave the drawer open if other items remain and close it otherwise. A robot may therefore reach the nominal goal while selecting the wrong object, violating the requested order, leaving an incorrect terminal state, or disturbing a protected object. Task completion alone does not establish complete instruction following.

Existing manipulation benchmarks primarily study task success, generalization across scenes, and long-horizon execution~\cite{james2020rlbench,mees2021calvin,liu2023libero,nasiriany2024robocasa,zhang2024vlabench}. Recent work has also examined linguistic robustness~\cite{zhou2025liberopro,fei2025liberoplus,kim2026liberopara}, user preferences~\cite{li2026liberoperm}, safe execution~\cite{hu2025vlsa,zhang2025vlaarena,cui2026liberosafety}, and logical instructions~\cite{guo2026robofollow}, but these directions commonly isolate a particular form of language variation, preference, or behavioral boundary. 
A unified evaluation is still needed to answer three related questions: whether a policy follows an explicit requirement, whether it maintains several requirements simultaneously, and whether it follows a conditional instruction that connects an observable condition to an applicable requirement. Reporting task success or final requirement satisfaction alone may also mistake outcomes caused by default behavior, initial states, or scene layouts for reliable instruction following.

Constructing such evaluation data is challenging. An added requirement must be meaningful for the original task and scene: a small container may not support useful spatial distinctions, physically dependent subgoals cannot be reordered arbitrarily, and individually valid requirements may conflict when combined. Instructions must also remain natural and concise while preserving both the base task and every added requirement. Omitting an object or unintentionally introducing an additional requirement creates a mismatch between the instruction presented to the policy and the criterion used to evaluate it. Manually discovering, rewriting, and validating these details task by task substantially limits benchmark scale, coverage, and transfer to new task collections.

We introduce IFRoboEval, a benchmark for fine-grained robot instruction following grounded in everyday user needs. 
Within the scope of explicit requirements that are observable and automatically evaluable, we organize common user requirements into four categories: target selection, terminal state, event ordering, and process behavior. IFRoboEval evaluates these requirements along three dimensions: individual requirements, simultaneous satisfaction, and conditional composition. It therefore examines not only whether a policy completes the base task, but also whether it follows specific requirements, preserves them under composition, and changes its behavior according to the condition--requirement relation expressed in the instruction.

To construct such data reliably and at scale, we develop a task-generic data synthesis pipeline. 
Given an existing task and its simulated scene, the method discovers applicable fine-grained requirements and generates natural-language instructions, necessary scene variants, and corresponding automatic evaluation configurations.
By reusing shared requirement definitions, composition logic, and evaluation procedures, the method reduces task-specific design, rewriting, and manual review. 
With a lightweight adapter for a new dataset, the same synthesis process can also be transferred across task collections and simulation benchmarks without redesigning the complete generation framework.

We use IFRoboEval to evaluate current robot policies across individual, simultaneous, and conditional requirements. By distinguishing nominal task completion, full requirement satisfaction, and instruction-induced behavioral change, the evaluation reveals omitted requirements, degradation under composition, and failures to respond to conditional instructions that conventional task-success metrics may conceal.

Our contributions are as follows:
\begin{itemize}
    \item We introduce IFRoboEval, a benchmark for fine-grained robot instruction following grounded in everyday user needs. It organizes common and explicit user  requirements into target selection, terminal state, event ordering, and process behavior, and evaluates them through individual, simultaneous, and conditional compositions.
    \item We develop a cost-effective, reusable, and cross-dataset synthesis method that generates natural-language instructions, scene variants, and automatic evaluation configurations from existing tasks, reducing task-specific design and manual review while supporting expansion to new task collections and simulation benchmarks.
    \item We systematically evaluate current robot policies on IFRoboEval, examining the gap between nominal task completion and reliable instruction following, particularly under multiple requirements and conditional instructions.
\end{itemize}

\section{Related Work}
\label{sec:related_work}

\subsection{Vision-Language-Action Models}

Generalist robot policies combine large-scale robot training~\cite{brohan2023rt1}, vision--language knowledge transfer~\cite{brohan2023rt2}, and cross-embodiment experience~\cite{openx2024}.
Open policies support adaptation to downstream tasks~\cite{octo2024,kim2024openvla,black2024pi0,black2025pi05,nvidia2025grootn1}, while PaLM-E incorporates continuous sensory inputs for embodied reasoning and planning~\cite{driess2023palme}.
Further work improves adaptation and deployment efficiency~\cite{kim2025openvlaoft,shukor2025smolvla} and supports modular development~\cite{community2026starvla}.
Policies also differ in action generation, including diffusion~\cite{chi2023diffusionpolicy} and action chunking~\cite{zhao2023act}.
Other work adds visual reasoning and reinforcement-learning-based post-training~\cite{wang2026vlathinker,ye2025vlar1}.
These advances provide diverse policies for studying responses to fine-grained language requirements.
Task success alone does not establish whether a policy responds to every requirement in an instruction.

\subsection{Robot Instruction Following}

Language-guided planning grounds instructions through affordance-based skill selection~\cite{ichter2023saycan}, program generation~\cite{liang2023codeaspolicies,singh2023progprompt}, and spatial value maps~\cite{huang2023voxposer}.
Recent benchmarks examine language responsiveness: LIBERO-PRO and LIBERO-Plus perturb scenes and instructions~\cite{zhou2025liberopro,fei2025liberoplus}; LIBERO-X probes grounding across difficulty levels~\cite{wang2026liberox}, whereas LIBERO-Para evaluates paraphrase robustness~\cite{kim2026liberopara}.
LIBERO-PeRM studies preferences and their composition~\cite{li2026liberoperm}.
SafeLIBERO and LIBERO-Safety assess safety constraints~\cite{hu2025vlsa,cui2026liberosafety}, while VLA-Arena varies task difficulty to characterize capability limits~\cite{zhang2025vlaarena}.
RoboFollow introduces multiple possible behaviors within scenes to analyze instruction understanding and execution~\cite{guo2026robofollow}.
InstructMove uses semantic distractors to make object and destination selection depend on language~\cite{zhao2026instructmove}.
Complementing these efforts, IFRoboEval organizes explicit, automatically evaluable requirements into target selection, terminal state, event ordering, and process behavior.
It compares their individual satisfaction, simultaneous satisfaction, and selection under conditional instructions.
Matched comparisons distinguish responses to explicit requirements from compliant outcomes already produced under the base instruction.

\begin{figure*}[t]
    \centering
    \includegraphics[width=\textwidth]{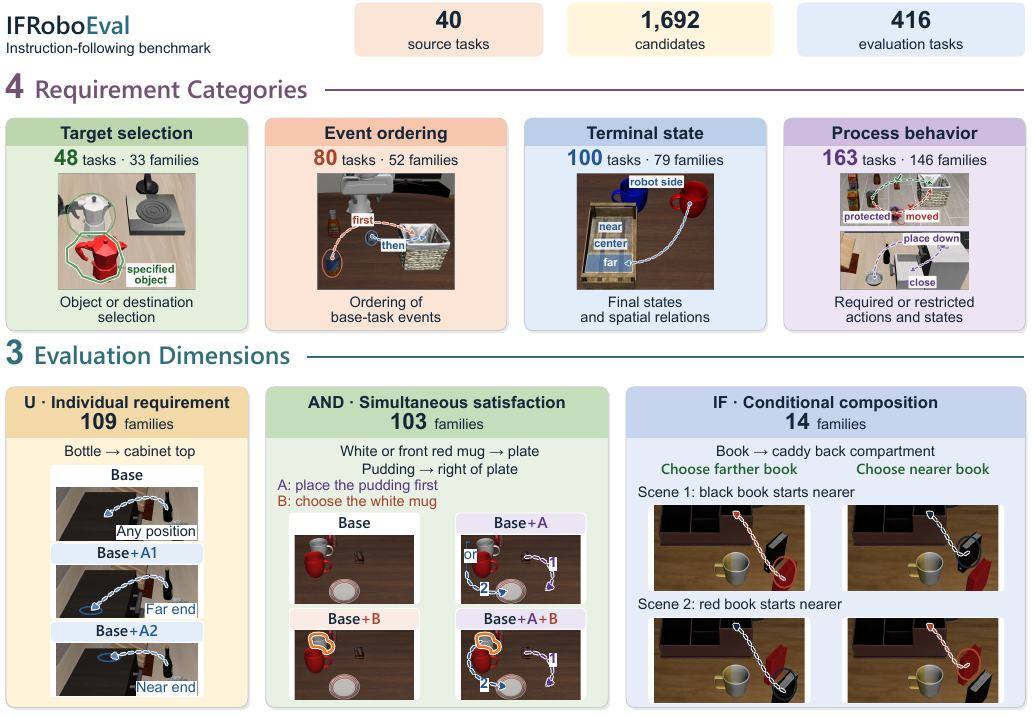}
    \caption{\textbf{Overview of IFRoboEval.}
    Four requirement categories span individual requirements (U),
    simultaneous satisfaction (AND), and conditional composition (IF).
    Category counts overlap across 304 nonconditional tasks, including
    direct branch controls; 62 Base controls and 50 conditional tasks
    complete the 416-task set.
    Annotations illustrate requirements and matched comparisons;
    dashed paths are schematic, not executed trajectories.}
    \label{fig:ifroboeval-overview}
\end{figure*}

\subsection{Manipulation Benchmarks and Data Synthesis}

Manipulation benchmarks cover multi-task learning and generalizable skills~\cite{yu2020metaworld,gu2023maniskill2}, as well as diverse tasks and language-conditioned long-horizon execution~\cite{james2020rlbench,mees2021calvin}.
Other benchmarks study multimodal prompting and extended reasoning~\cite{jiang2022vima,zhang2024vlabench}, lifelong knowledge transfer~\cite{liu2023libero}, and household activities~\cite{li2023behavior1k}.
RoboCasa expands everyday simulation environments and task data~\cite{nasiriany2024robocasa}; RoboTwin~2.0 generates bimanual demonstrations with domain randomization~\cite{chen2025robotwin2}; MimicGen adapts a small set of human demonstrations to new contexts~\cite{mandlekar2023mimicgen}.
IFRoboEval instead derives fine-grained requirements from existing tasks and scenes, producing natural-language instructions with corresponding automatic evaluation configurations.
Scene variants are generated where needed, allowing existing tasks to support requirements unavailable in their original configurations.
Reusable requirement definitions and composition procedures support cross-task application, while dataset adapters enable extension to additional simulation benchmarks.

\section{IFRoboEval Benchmark}
\subsection{Fine-Grained Instruction-Following Space}
\label{sec:eval_space}

A manipulation task often admits multiple successful executions, but not all satisfy the user's request. IFRoboEval evaluates whether a robot completes the base task while following requirements. These requirements may apply individually, jointly, or conditionally. Figure~\ref{fig:ifroboeval-overview} summarizes the requirement categories and evaluation dimensions.

Given an initial scene $s_0$ and a natural-language instruction $l$, a robot policy produces a trajectory $\tau$. Let $T(\tau)$ denote base-task completion and $\mathcal{R}_{\mathrm{act}}(s_0,l)$ the set of active requirements. Full instruction success requires
\[
T(\tau)=1
\land
\bigwedge_{r\in\mathcal{R}_{\mathrm{act}}(s_0,l)}r(\tau)=1.
\]
Each requirement is evaluated from observable simulator states or execution events. A related principle appears in text-based instruction evaluation, where IFEval tests compliance with programmatically verifiable requirements~\cite{zhou2023ifeval}. FollowBench examines progressively added constraints, while ComplexBench makes constraint composition an explicit evaluation target~\cite{jiang2024followbench,wen2024complexbench}.

\paragraph{Requirement categories.}
IFRoboEval organizes user requirements around the selected entities, terminal states, ordering of existing operations, and execution processes.

\noindent\textbf{\textit{Target selection}}\enspace
identifies the manipulated object or destination through categories, attributes, or spatial relations. For example, ``place the black bowl on the left in the tray'' identifies the manipulated object, whereas ``in the tray on the right'' specifies the destination.

\noindent\textbf{\textit{Terminal state}}\enspace
specifies object states or spatial relations at task completion, such as ``place the bowl at the center of the tray'' or ``leave the drawer closed.'' These requirements do not themselves prescribe the execution process.

\noindent\textbf{\textit{Event ordering}}\enspace
specifies temporal relations among operations or subgoal-completion events already involved in the base task. For example, ``place the bowl first, then the cup'' requires the two placement events to occur in the specified order.

\noindent\textbf{\textit{Process behavior}}\enspace
specifies required, prohibited, or continuously maintained behaviors and states during execution. For example, ``never move the blue cup'' requires continuous protection, while ``put the object down on the tray before storing it'' adds an intermediate placement. Both require evaluation of the execution history.

\begin{figure*}[t]
    \centering
    \includegraphics[width=\textwidth]{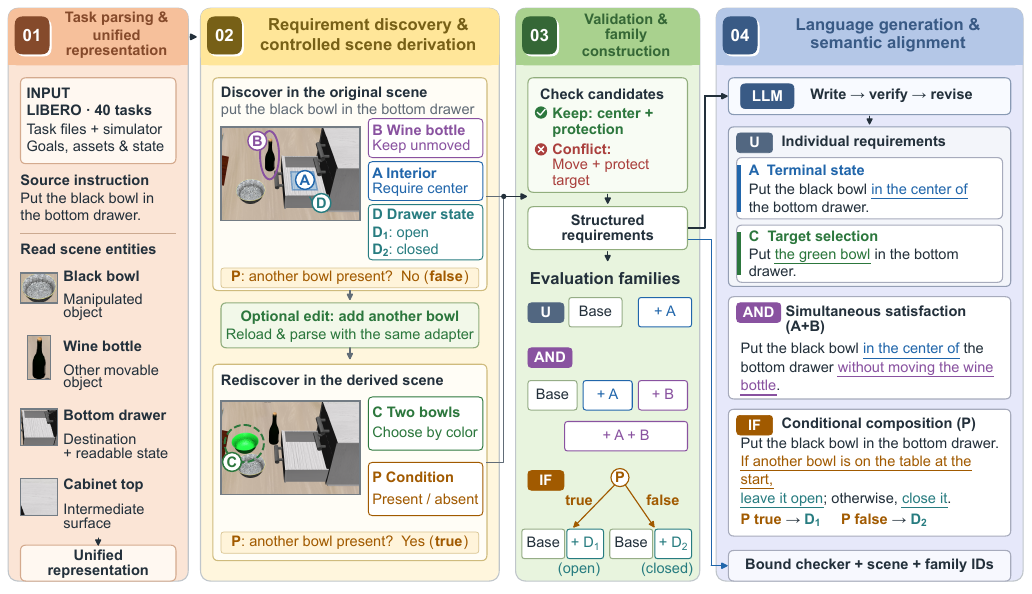}
    \caption{\textbf{Task-generic evaluation data synthesis}, illustrated with a simplified bowl-storage task. Requirement discovery uses the original scene or a controlled scene variant. Each variant passes through the same parsing and discovery procedure. Validated candidates form U, AND, and IF evaluation families. A shared structured specification supplies the instructions and checker bindings.}
    \label{fig:data_synthesis_pipeline}
\end{figure*}

\paragraph{Evaluation dimensions.}
Building on these four categories, IFRoboEval evaluates individual requirements, simultaneous satisfaction, and conditional composition.

\noindent\textbf{\textit{Individual requirements (U)}}\enspace
examine whether a robot follows one explicit requirement while completing the base task. For requirement $r_A$, we pair a base instruction $I_0$ with an augmented instruction $I_A$ under the same initial scene. The base control identifies compliant outcomes that occur even without the explicit requirement. This helps distinguish default behavior from instruction-induced change.

\noindent\textbf{\textit{Simultaneous satisfaction (AND)}}\enspace
examines whether multiple requirements are satisfied when expressed together. For requirements $r_A$ and $r_B$, we construct four matched conditions:
\[
I_0,\quad I_A,\quad I_B,\quad I_{AB}.
\]
The individual instructions provide separate references. The joint instruction tests simultaneous satisfaction and whether each requirement is retained when the other is added. Simultaneous satisfaction imposes no action order unless the instruction includes an ordering requirement.

\noindent\textbf{\textit{Conditional composition (IF)}}\enspace
examines whether a robot determines the applicable requirement from an observable scene condition. Let $c(s_0)$ denote the initial-scene condition and $M_l$ the condition--requirement mapping specified by the instruction:
\[
\mathcal{R}_{\mathrm{act}}(s_0,l)=M_l(c(s_0)).
\]
For example, ``after storing the object, leave the drawer open if other items remain to be stored; otherwise, close it.'' The base task remains unchanged, while the condition determines the required terminal state. The active requirement contributes to full instruction success for that execution.

\textbf{A correct outcome on one conditional instance may still arise from fixed behavior.} Complete conditional families therefore include matched true/false scenes and instructions with reversed branch mappings. These comparisons test responses to both scene conditions and language mappings. Direct instructions for each branch provide execution-capability controls; Section~\ref{sec:metrics} defines the corresponding metrics.

The four categories describe what users require, whereas the three dimensions specify how those requirements are evaluated. A related separation between capabilities and test types underlies behavioral testing with CheckList~\cite{ribeiro2020checklist}. Each instance uses requirements that are compatible with the base goal and scene and can be reliably evaluated.

\subsection{Task-Generic Evaluation Data Synthesis}
\label{sec:data_synthesis}

Figure~\ref{fig:data_synthesis_pipeline} outlines how IFRoboEval extends existing manipulation tasks into evaluation data comprising instructions, scenes, checker configurations, and family relations. The pipeline operates on unified task and scene representations rather than task-specific rules. These representations cover objects and goals, together with states, spatial relations, and observable events. Structured task descriptions have precedents in BEHAVIOR, which expresses household activities through predicate-based initial and goal conditions~\cite{srivastava2022behavior}. Modular simulation frameworks such as robosuite likewise expose reusable components for constructing manipulation tasks~\cite{zhu2020robosuite}.

\noindent\textbf{Task parsing and unified representation.}
A dataset adapter maps source instructions and task goals into this shared representation. It also maps scene entities and their initial states, together with the dataset's native predicates. The adapter isolates these dataset-specific parsing and state-access operations, along with checker bindings, from the reusable synthesis modules. In language-based planning, SayPlan uses 3D scene graphs and simulator feedback, while ProgPrompt specifies available actions and objects in programmatic prompts~\cite{rana2023sayplan,singh2023progprompt}.

\noindent\textbf{Requirement discovery and controlled scene derivation.}
The system searches for requirements supported by alternative objects or readable scene states. It also considers independently observable subgoals and surfaces that permit intermediate placements. Each candidate is grounded in concrete entities and an executable evaluator.

Candidates are generated directly when the original scene supports them. Otherwise, controlled scene variants introduce distinguishable objects or editable initial states, or create paired true/false conditions. These changes preserve the base-task semantics. Each derived scene is reloaded and reparsed before passing through the same discovery procedure to verify that the base task and added requirements remain supported.

Programmatic rules drive discovery, while language or vision-language models assist with omission detection, reference resolution, and plausibility checking within the available scene evidence.

\noindent\textbf{Validation and evaluation-family construction.}
Candidates are checked for evaluability, meaningful distinction, and compatibility with the base goal. They are then organized into U, AND, and IF families. Composed requirements are rechecked for redundancy and conflict.

\noindent\textbf{Language generation and semantic alignment.}
\textbf{Instructions and checker configurations derive from the same structured specification.} Object names follow source instructions and asset metadata; modifiers are added only when needed to resolve ambiguity. Each generated instruction is checked to ensure that it preserves the base task and states every requirement with clear references. If a mismatch is found, the language is corrected while the evaluator remains fixed.

\noindent\textbf{Cross-dataset extension.}
Outputs retain source, scene, initial-state, family, and checker bindings for matched evaluation. Dataset adapters enable reuse of the shared synthesis core across task collections. We assess this extensibility on additional LIBERO tasks and RoboCasa through candidate scale, task coverage, runtime, model usage, and review cost.

\begin{table*}[t]
\centering
\caption{Main results (\%). FIS: Full Instruction Success; TSR: base Task Success Rate. U covers 53 families (12 target, 8 terminal, 9 order, 24 process); All FIS aggregates families, not category averages. AND and IF cover 103 and 14 families, respectively. IF-FIS measures per-instance compliance; mapping consistency is analyzed separately.}
\label{tab:main_results}
\begingroup
\definecolor{IFhead}{HTML}{EEEEEE}
\definecolor{IFblueband}{HTML}{EDF4FA}
\definecolor{IFgreenband}{HTML}{EFF5F1}
\definecolor{IFpeachband}{HTML}{FCF1E8}
\definecolor{IFsuccess}{HTML}{37769B}
\definecolor{IFunmet}{HTML}{D4936E}
\definecolor{IFfailure}{HTML}{E2E6E7}
\small
\setlength{\tabcolsep}{3.8pt}
\renewcommand{\arraystretch}{1.08}
\newcommand{\IFresultbar}[3]{\hbox{\color{IFsuccess}\rule{#1pt}{2.6pt}\color{IFunmet}\rule{#2pt}{2.6pt}\color{IFfailure}\rule{#3pt}{2.6pt}}}
\renewcommand{\arraystretch}{1.08}
\scalebox{0.92}{%
\begin{tabular}{@{}l *{4}{c} @{\hspace{0.8em}} c @{\hspace{0.9em}} c @{\hspace{0.9em}} c @{}}
\toprule
\rowcolor{IFhead}
& \multicolumn{5}{c}{\cellcolor{IFhead}\shortstack{\textbf{U: Individual}\\[-1pt]\textbf{Requirements}}}
& \cellcolor{IFhead}\shortstack{\textbf{AND: Simultaneous}\\[-1pt]\textbf{Satisfaction}}
& \cellcolor{IFhead}\shortstack{\textbf{IF: Conditional}\\[-1pt]\textbf{Composition}} \\
\cmidrule(lr){2-6}\cmidrule(lr){7-7}\cmidrule(lr){8-8}
\rowcolor{IFhead}
\textbf{Model}
& \shortstack{\textbf{Target}\\\textbf{FIS}}
& \shortstack{\textbf{Terminal}\\\textbf{FIS}}
& \shortstack{\textbf{Order}\\\textbf{FIS}}
& \shortstack{\textbf{Process}\\\textbf{FIS}}
& \shortstack{\textbf{All}\\\textbf{FIS / TSR}}
& \textbf{FIS / TSR}
& \shortstack{\textbf{Per-instance}\\\textbf{FIS / TSR}} \\
\midrule
OpenVLA-OFT & \cellcolor{IFblueband}20.83 & \cellcolor{IFblueband}0.00 & \cellcolor{IFblueband}33.33 & \cellcolor{IFblueband}0.00 & \shortstack{10.38\,/\,24.53\\[1.5pt]\IFresultbar{7.2660}{9.9050}{52.8290}} & \shortstack{0.97\,/\,12.62\\[1.5pt]\IFresultbar{0.6790}{8.1550}{61.1660}} & \shortstack{3.57\,/\,7.14\\[1.5pt]\IFresultbar{2.4990}{2.4990}{65.0020}} \\[1.5pt]
$\pi_{0.5}$ & \cellcolor{IFblueband}35.21 & \cellcolor{IFblueband}2.50 & \cellcolor{IFblueband}\textbf{39.72} & \cellcolor{IFblueband}47.71 & \shortstack{36.70\,/\,\textbf{70.71}\\[1.5pt]\IFresultbar{25.6900}{23.8070}{20.5030}} & \shortstack{28.68\,/\,74.08\\[1.5pt]\IFresultbar{20.0760}{31.7800}{18.1440}} & \shortstack{\textbf{35.45}\,/\,\textbf{75.18}\\[1.5pt]\IFresultbar{24.8150}{27.8110}{17.3740}} \\[1.5pt]
GR00T N1.7 & \cellcolor{IFblueband}28.75 & \cellcolor{IFblueband}0.94 & \cellcolor{IFblueband}30.00 & \cellcolor{IFblueband}46.77 & \shortstack{32.92\,/\,54.39\\[1.5pt]\IFresultbar{23.0440}{15.0290}{31.9270}} & \shortstack{17.96\,/\,60.23\\[1.5pt]\IFresultbar{12.5720}{29.5890}{27.8390}} & \shortstack{27.86\,/\,49.55\\[1.5pt]\IFresultbar{19.5020}{15.1830}{35.3150}} \\[1.5pt]
SmolVLA & \cellcolor{IFblueband}1.04 & \cellcolor{IFblueband}0.00 & \cellcolor{IFblueband}12.22 & \cellcolor{IFblueband}5.10 & \shortstack{4.62\,/\,6.75\\[1.5pt]\IFresultbar{3.2340}{1.4910}{65.2750}} & \shortstack{1.84\,/\,4.08\\[1.5pt]\IFresultbar{1.2880}{1.5680}{67.1440}} & \shortstack{0.00\,/\,0.00\\[1.5pt]\IFresultbar{0.0000}{0.0000}{70.0000}} \\[1.5pt]
DM0.5 & \cellcolor{IFblueband}\textbf{44.79} & \cellcolor{IFblueband}\textbf{5.62} & \cellcolor{IFblueband}37.78 & \cellcolor{IFblueband}45.73 & \shortstack{38.11\,/\,68.92\\[1.5pt]\IFresultbar{26.6770}{21.5670}{21.7560}} & \shortstack{\textbf{34.12}\,/\,\textbf{83.19}\\[1.5pt]\IFresultbar{23.8840}{34.3490}{11.7670}} & \shortstack{18.21\,/\,59.55\\[1.5pt]\IFresultbar{12.7470}{28.9380}{28.3150}} \\[1.5pt]
StarVLA & \cellcolor{IFblueband}36.04 & \cellcolor{IFblueband}3.12 & \cellcolor{IFblueband}35.28 & \cellcolor{IFblueband}\textbf{60.42} & \shortstack{\textbf{41.98}\,/\,68.49\\[1.5pt]\IFresultbar{29.3860}{18.5570}{22.0570}} & \shortstack{25.09\,/\,70.46\\[1.5pt]\IFresultbar{17.5630}{31.7590}{20.6780}} & \shortstack{32.23\,/\,71.43\\[1.5pt]\IFresultbar{22.5610}{27.4400}{19.9990}} \\[1.5pt]
\bottomrule
\end{tabular}
}%
\par\vspace{3pt}
{\scriptsize
\textcolor{IFsuccess}{\rule{8pt}{5pt}}\ Complete instruction success\quad
\textcolor{IFunmet}{\rule{8pt}{5pt}}\ Task succeeds, requirements unmet\quad
\textcolor{IFfailure}{\rule{8pt}{5pt}}\ Task fails\quad
\textit{Each bar: 0--100\%.}}
\endgroup
\end{table*}

\subsection{Evaluation Metrics}
\label{sec:metrics}

\paragraph{Primary metric.}
Our primary metric is Full Instruction Success (FIS):
\[
\mathrm{FIS}=P(T\land R),
\]
where $R$ denotes satisfaction of all active requirements. FIS is reported separately for U, AND, and IF.
For U, we additionally report category-specific results for target selection, terminal state, event ordering, and process behavior. We also report Task Success Rate (TSR),
\[
\mathrm{TSR}=P(T),
\]
as a supporting measure of base-task capability. Task success is also a standard outcome in manipulation benchmarks such as RLBench and LIBERO~\cite{james2020rlbench,liu2023libero}. \textbf{The gap between TSR and FIS captures executions that complete the base task but fail to satisfy the full instruction.}

\paragraph{Individual requirements.}
To distinguish instruction-induced improvement from default compliance, we define Adherence Gain (AG):
\[
\mathrm{AG}
=
P(T\land r_A\mid I_A)
-
P(T\land r_A\mid I_0).
\]
We report it together with the change in task success,
\[
\Delta T
=
P(T\mid I_A)
-
P(T\mid I_0),
\]
so that increased compliance can be distinguished from reduced task completion. Both use matched initial scenes and paired samples.

\paragraph{Simultaneous satisfaction.}
FIS on $I_{AB}$ measures whether the base task and both requirements are completed together. We additionally measure how adding one requirement affects the other:
\[
\Delta_A
=
P(T\land r_A\mid I_{AB})
-
P(T\land r_A\mid I_A),
\]
with $\Delta_B$ defined analogously. Failure decomposition and four-condition interaction analyses are reported in the supplementary material.

\paragraph{Conditional composition.}
The primary conditional metric remains
\[
\mathrm{IF\mbox{-}FIS}=P(T\land r_{\mathrm{act}}),
\]
where $r_{\mathrm{act}}$ is selected by the initial condition and the instruction mapping. Unless exclusivity is explicitly required, satisfying the inactive branch does not invalidate IF-FIS.

For branch-distinguishable tasks, we additionally compare direct and conditional instructions using the same strict endpoint. Success requires completion of the base task and realization of the required exclusive branch. Reversed-mapping pairs distinguish correct switches from switches in the opposite direction. The remaining pairs either retain the same branch or fail to produce distinguishable branch outcomes. Complete families further test whether behavior varies with both the scene condition and the language mapping. These analyses diagnose conditional behavior without replacing FIS; their complete definitions are provided in the supplementary material.

\section{Experiments}
\label{sec:experiments}

We evaluate whether successful manipulation translates into compliance with explicit user requirements. The main experiment measures full instruction success across U, AND, and IF. Matched comparisons test whether stating a requirement changes behavior and whether that response is retained when requirements are combined. Conditional evaluations then test whether behavior follows the mapping between a scene condition and the required branch.

\noindent\textbf{Evaluation data.}\enspace
We apply the pipeline in Section~\ref{sec:data_synthesis} to 40 tasks from the four standard LIBERO suites~\cite{liu2023libero}, obtaining 1,692 records: 62 Base controls and 1,630 requirement-augmented candidates. After checking scene applicability, plausibility, and instruction--evaluation consistency and constructing conditional families, we retain 416 unique evaluation tasks across U, AND, and IF.

\noindent\textbf{Evaluated models.}\enspace
We evaluate OpenVLA-OFT~\cite{kim2025openvlaoft}, $\pi_{0.5}$~\cite{black2025pi05}, GR00T N1.7~\cite{nvidia2026grootn17}, SmolVLA~\cite{shukor2025smolvla}, DM0.5~\cite{dexmal2026dm05}, and StarVLA~\cite{community2026starvla}, spanning different architectures and action-generation approaches. GR00T N1.7 uses our checkpoint fine-tuned on the four-suite LIBERO mixture; other models use officially released LIBERO checkpoints.

\noindent\textbf{Evaluation protocol.}\enspace
Each model is evaluated for 20 rollouts per task. Matched instructions start from the same saved scene state. Rollouts are limited to 600 control steps, followed by 10 stability-check steps. We report U, AND, and IF separately using the metrics in Section~\ref{sec:metrics}. U main results use 85 target tasks from 53 families, excluding controls and duplicate family memberships; matched analyses retain 107 of 109 U families with adjudicable outcomes across six models. Checkpoint, runtime, and statistical details are provided in the supplementary material for reproducibility~\cite{henderson2018rlmatters}.

\begin{figure}[t]
\centering
\includegraphics[width=\columnwidth]{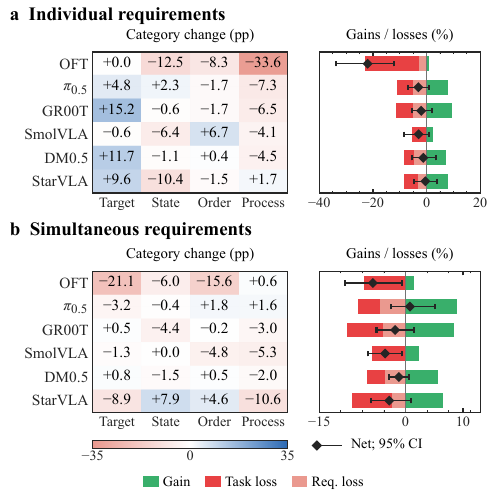}
\caption{\textbf{Matched responses for (a) individual and (b) combined requirements.}
Left: category changes (percentage points). Right: gains and losses in
$T\land r$; unchanged outcomes are omitted. Diamonds show net changes with
95\% source-task cluster intervals. U and AND use 107 and 97 families;
AND averages the local A/B comparisons. Coverage and aggregation are detailed
in the supplementary material.}
\label{fig:requirement_responses}
\end{figure}

\subsection{Task Completion and Full Instruction Success}
\label{sec:overall_results}

Table~\ref{tab:main_results} shows that \textbf{task completion frequently leaves
instruction requirements unmet}. For $\pi_{0.5}$, TSR reaches 70.71\%,
74.08\%, and 75.18\% on U, AND, and IF, while FIS is 36.70\%, 28.68\%,
and 35.45\%, respectively. Category-level results further expose differences:
StarVLA reaches 60.42\% process-behavior FIS, whereas all models obtain at most
5.62\% on the evaluated terminal-state subset. On this subset, $\pi_{0.5}$
achieves 67.81\% TSR but only 2.50\% FIS, so low instruction success cannot
be attributed entirely to failed manipulation. Per-instance IF-FIS likewise
measures individual outcomes; whether these outcomes respond consistently to
the condition and language mapping is examined below.

\begin{figure}[t]
\centering
\includegraphics[width=\columnwidth]{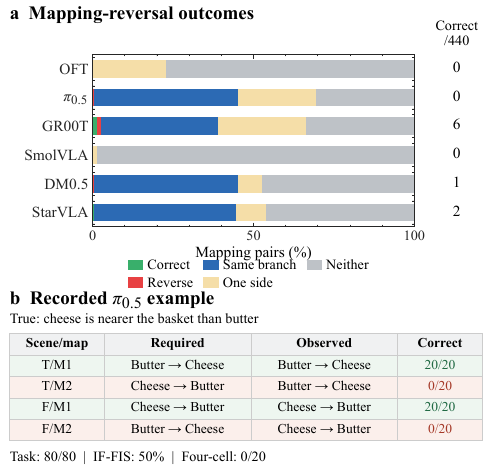}
\caption{\textbf{Conditional behavior and a recorded four-cell example.}
(a) 440 mapping-reversal pairs per model from 11 families and nine source
tasks; counts show correct switches without requiring task success.
No pair has a both-branch or unknown outcome. (b) Required and observed
orders for $\pi_{0.5}$ under opposite mappings M1/M2. The observed pattern
holds for all 20 seeds. Event times and direct controls appear in
the supplementary material.}
\label{fig:conditional_responses}
\end{figure}

\begin{table*}[t]
\centering
\caption{Candidate expansion and generation time (min:s), with language
quality and cost measured on separate samples. Sampling and audit details
are provided in the supplementary material.}
\label{tab:expansion-transfer-cost}
\par\vspace{2pt}
\begingroup
\fontsize{8}{9.2}\selectfont
\setlength{\tabcolsep}{2pt}
\renewcommand{\arraystretch}{1.0}
\begin{tabular*}{\linewidth}{@{\extracolsep{\fill}}lrrrrrrrrr@{}}
\toprule
& \multicolumn{4}{c}{\textbf{Candidate generation}}
& \multicolumn{5}{c}{\textbf{Language samples}} \\
\cmidrule(lr){2-5}\cmidrule(l){6-10}
\shortstack[l]{Dataset\\scope}
& \shortstack[r]{Input / producing\\tasks}
& \shortstack[r]{1 / 2 / 3-req.\\candidates}
& \shortstack[r]{Total\\candidates}
& \shortstack[r]{Batch\\time}
& \shortstack[r]{Panels /\\instr.}
& \shortstack[r]{Auto\\pass}
& \shortstack[r]{Human\\valid}
& \shortstack[r]{Total\\tokens}
& \shortstack[r]{Tokens / 100\\added instr.} \\
\midrule
LIBERO-40 & 40 / 39 & 330 / 658 / 642 & 1,630 & 1:40 & 24 / 72
& \shortstack[r]{70/72\\(97.2\%)}
& \shortstack[r]{67/72\\(93.1\%)} & 220,147 & 458,640 \\
\addlinespace[1pt]
LIBERO-130 & 130 / 124 & 970 / 1,850 / 1,679 & 4,499 & 5:23 & 24 / 72$^{\dagger}$
& \shortstack[r]{68/72\\(94.4\%)}
& \shortstack[r]{52/72\\(72.2\%)} & 189,337 & 394,452 \\
\addlinespace[1pt]
RoboCasa-364 & 364 / 159 & 1,185 / 3,789 / 9,354 & 14,328 & 27:25 & 24 / 72
& \shortstack[r]{60/72\\(83.3\%)}
& \shortstack[r]{46/72\\(63.9\%)} & 322,687 & 672,265 \\
\midrule
\textbf{Sample total} & --- & --- & --- & --- & \textbf{72 / 216}
& \shortstack[r]{\textbf{198/216}\\\textbf{(91.7\%)}}
& \shortstack[r]{\textbf{165/216}\\\textbf{(76.4\%)}}
& \textbf{732,171} & --- \\
\bottomrule
\end{tabular*}
\endgroup
\end{table*}

\subsection{Responses to Added Requirements}
\label{sec:individual_results}

Matched base and augmented instructions reveal responses that overall means
obscure (Figure~\ref{fig:requirement_responses}a). Across 107 matched families,
all models have non-positive overall AG point estimates. DM0.5 already achieves
47.22\% compliant completion without the added requirement, versus 46.00\%
with it, illustrating substantial default compliance. However, GR00T's
target-selection AG is $+15.19$ percentage points, compared with $-6.47$ for
process behavior; DM0.5 also obtains $+11.73$ points for target selection
despite an overall AG of $-1.23$. Thus, \textbf{an absent overall gain does not imply
uniformly absent responses}. The transition decomposition further separates
gains in compliant completion from losses accompanied by task failure or
unmet requirements. For OpenVLA-OFT, 20.09\% of matched comparisons change
from compliant completion to task failure, accounting for most of its negative
AG. Category estimates are exploratory; intervals and coverage appear in
the supplementary material.

\subsection{Gains and Losses under Composition}
\label{sec:composition_results}

\textbf{Small net changes can conceal substantial gains and losses} when another
requirement is added (Figure~\ref{fig:requirement_responses}b). Averaging the
two matched requirement comparisons within each family, $\pi_{0.5}$ gains
compliant completion in 9.04\% of comparisons but loses it in 8.26\%, leaving
a net change of only $+0.78$ percentage points. Of all matched comparisons, 4.37\%
lose the examined requirement while the base task still succeeds, separating
this failure from unsuccessful manipulation. Changes also differ by category:
StarVLA shows a $+7.91$-point matched change for terminal-state requirements
and a $-10.63$-point change for process requirements. These results identify which
outcomes change under composition; a low AND-FIS alone cannot establish that
combining requirements caused the losses.

\subsection{Conditional Outcomes and Mapping Responses}
\label{sec:conditional_results}

Direct branch execution is already imperfect: across 12 matched families,
$\pi_{0.5}$ achieves 27.71\% strict success under direct instructions and
25.94\% under conditional instructions using the same endpoint.
\textbf{Nonzero per-instance IF-FIS coexists with few correct mapping switches}
(Figure~\ref{fig:conditional_responses}a). Across 440 same-scene reversal pairs
per model, GR00T, DM0.5, and StarVLA produce only 6, 1, and 2 correct switches,
respectively, without gating on task success; the other models produce none.
No model realizes the required branch across all four condition--mapping
combinations in any of its 220 panels.

The recorded case in Figure~\ref{fig:conditional_responses}b shows why
individual successes are insufficient. In a cream-cheese-and-butter task,
$\pi_{0.5}$ completes the base task in all 80 conditional executions, but
produces the same scene-dependent ordering under both mappings across all
20 seeds. This yields \textbf{50\% per-instance IF-FIS yet no correct four-cell panel}.
Opposite-order direct instructions also fail in both scenes, so the limitation
is not specific to conditional wording. The paired evidence identifies a
failure to adjust the observed order to the language mapping without assigning
an unobserved internal cause.

\subsection{Expansion Scale, Cross-Benchmark Reuse, and Runtime Cost}
\label{sec:expansion-transfer-cost}

We evaluate candidate expansion and batch runtime on LIBERO-40, LIBERO-130,
and RoboCasa-364, reusing shared generation modules through dataset-specific
adapters. Three fixed language samples separately measure writing and review
costs.

Table~\ref{tab:expansion-transfer-cost} reports 1,630, 4,499, and 14,328
candidates, generated in 1:40, 5:23, and 27:25 without language-model calls or
policy rollouts. The RoboCasa adapter fully reads 300/364 goals; 159 tasks
yield candidates. This demonstrates \textbf{cross-benchmark pipeline reuse after
adaptation}, rather than universal task support.

Language processing consumes 732,171 tokens. Automatic review accepts 198/216
instructions (91.7\%), whereas one human reviewer judges 165/216 (76.4\%) valid; 43 automatically accepted outputs are judged invalid. The reviewer reports
57 minutes in total, averaging 15.8 seconds per instruction. These results
quantify candidate expansion and sampled processing effort, while showing
that automatic review still requires improvement. The timing measures output
auditing, not savings over manual task construction.

\section{Conclusion}
\label{sec:conclusion}

IFRoboEval benchmarks fine-grained robot instruction following across target selection, terminal state, event ordering, and process behavior. Its pipeline combines rules, simulation, and language models to generate instructions, scene variants, and evaluation configurations for individual, simultaneous, and conditional requirements. Six policies show gaps between task completion and full instruction success. Matched comparisons reveal default compliance, composition gains and losses, and few correct responses to reversed conditional mappings. Controlled comparisons thus help distinguish successful outcomes from observable instruction-dependent behavior.

\section*{LLM Usage Statement}

We used OpenAI ChatGPT and Codex to assist with research and manuscript
preparation, including coding, analysis, figure preparation, and writing
and editing. Language-model use for candidate checking and instruction
generation in the data-synthesis pipeline is described in
Section~\ref{sec:data_synthesis} and the supplementary material.
We reviewed and revised the AI-assisted content and take full
responsibility for all submitted content.

\clearpage
\maketitlesupplementary
\appendix
\setcounter{table}{0}
\renewcommand{\thetable}{S\arabic{table}}
\renewcommand{\theHtable}{supp.\arabic{table}}
\setlength{\textfloatsep}{11pt plus 2pt minus 2pt}
\setlength{\dbltextfloatsep}{11pt plus 2pt minus 2pt}
\setlength{\intextsep}{9pt plus 2pt minus 2pt}
\section{Evaluation inputs and requirement coverage}
\label{app:coverage}

An evaluation input consists of an instruction and a saved initial scene state. A family links the inputs used in a controlled comparison. For example, one saved scene can support both an unrestricted placement instruction and a pair of instructions specifying opposite ends of the same receptacle. Families can share an input. The evaluation uses 416 unique inputs from 33 of the 40 LIBERO source tasks. These comprise 62 Base inputs, 304 nonconditional inputs with explicit requirements (including direct branch controls), and 50 conditional inputs.

\begin{table}[ht]
\centering\small
\caption{Coverage by LIBERO suite. Inputs are counted once within each suite. Each family links the inputs for an individual (U), joint (AND), or conditional (IF) comparison.}
\label{tab:suite-coverage}
\setlength{\tabcolsep}{3pt}
\begin{tabular}{@{}lrrr@{}}
\toprule
Suite & Source tasks & Families & Unique inputs\\
\midrule
Spatial & 6 & 8 & 19\\
Object & 10 & 55 & 69\\
Goal & 7 & 46 & 110\\
Long (LIBERO-10) & 10 & 117 & 218\\
\midrule
Total & 33 & 226 & 416\\
\bottomrule
\end{tabular}
\end{table}

The 226 families in Table~\ref{tab:suite-coverage} comprise 109 U, 103 AND, and 14 IF families. Of the AND families, 102 have four cells and one has nine. Eleven IF families have eight cells and three have four.

\paragraph{What the requirements cover.}
Target selection occurs in 33 families from 12 source tasks. Color, initial position, or both distinguish the intended object. Event ordering occurs in 52 families from seven Long tasks. Terminal state occurs in 79 families from 18 tasks. The spatial requirements specify the center (59 families), near or far end (8 and 10), or left or right side (one each) of a receptacle or support surface. Other terminal requirements specify a device state (7) or a container state (2). Process behavior occurs in 146 families from 26 tasks. These protect an object's position (81), restrict which objects may move (51), or require an intermediate placement (21). A family can contribute to several categories or subtypes.

\paragraph{Checks on the released inputs.}
Before evaluation, we tested restoration for 64 scene cases and checked the entity and scoring-predicate bindings for all 416 inputs. Six policies subsequently completed 49,920 rollouts. Per-requirement outputs and the underlying state or event records support the matched analyses below. Section~\ref{app:expansion-cost} describes the separate language audit.

\section{What each requirement measures}
\label{app:predicates}

We denote base-task success by $T$ and a requirement predicate by $R$. Both refer to the entities bound when the input was generated. Terminal predicates read the settled final state. Event predicates read simulator samples spaced 0.002\,s apart.

\paragraph{Target selection and the shared base goal.}
Figure~2 of the main paper illustrates target selection with a black and a green bowl. In the corresponding released drawer family, the source instruction names the black bowl, whereas the evaluation scene contains both bowls. Its Base instruction reads \emph{put a bowl in the bottom drawer of the cabinet and close it.} Let $I_b$ and $I_g$ indicate that the black and green bowl, respectively, are in that drawer at the end, and let $D$ indicate that the drawer is closed. All three instructions share
\[
T=D\land (I_b\lor I_g).
\]
The selected-object predicates are $D\land I_b$ and $D\land I_g$. Placing just the green bowl in the drawer and closing it therefore satisfies Base and the green-bowl instruction. It leaves the black-bowl requirement unmet. In multi-goal tasks, selecting an alternative for one object preserves the other goals. Predicates tied to the selected role must hold for the same object.

\paragraph{Event order and device state.}
For an A-before-B instruction, both events must be absent initially and occur during execution. The first sample satisfying A must precede the first sample satisfying B. Events first seen in the same sample do not establish an order. A device or container state is evaluated with its bound native predicate. For example, the simulator tests whether a drawer is open and whether it is closed separately, which allows an intermediate position to satisfy neither endpoint.

\paragraph{Placement within a receptacle or support surface.}
The object must be released and its collision bounds must fit inside the target region with a 0.5\,cm margin. For centering, the object's center must lie within a horizontal distance of 2\,cm from the region center. For a named side or end, let $f$ be the available half-width on the relevant local axis after subtracting the object's half-width and the margin. The object's center must reach at least $\max(2.5\,\mathrm{cm},f/3)$ toward the named end, and the admissible end band must be at least 1.5\,cm wide. The initial robot position defines near and far. The initial front-camera view defines left and right. The named end follows the receptacle, so scoring uses its final pose. The checker returns \emph{unknown} if the region's vertical axis tilts more than $1^\circ$ from world vertical or if the required geometry or reference frame is unavailable.

\paragraph{Object motion and intermediate placement.}
Protecting an object requires its three-dimensional displacement from its initial position to stay within 1\,cm at every sample. Moving it away and returning it violates the requirement. An instruction allowing only specified objects to move applies the same test to every other movable object in the scene inventory. Both predicates measure translation. For intermediate placement, the object must satisfy the support predicate while remaining free of gripper contact for at least 0.1\,s continuously. This event must precede both its first arrival at the final destination and the first completion of the base task. A placement already present at reset does not count.

\section{Matched comparisons and statistical estimates}
\label{app:statistics}

Within a saved scene, instructions are compared at matched policy seeds. For each model, we average across seeds within a comparison, across comparisons within their original family, then equally across families. This keeps a nine-cell family at the same weight as a four-cell family. Source-task cluster bootstrap intervals use 2,000 resamples, keeping the families, instruction conditions, seeds, and models associated with a source task together.

\paragraph{Individual requirements.}
For a focal requirement $r$, we distinguish three execution outcomes, $C=T\land r$, $W=T\land\neg r$, or $F=\neg T$. The same predicate runs under Base, even when the instruction leaves $r$ unspecified. In that condition $W$ means the policy completed the base task without exhibiting the behavior of interest. Adherence gain (AG) is the change in $P(C)$ after adding $r$. Taking NCR as the decrease in $P(W)$ and $\Delta T$ as the change in task success gives $\mathrm{AG}=\mathrm{NCR}+\Delta T$ on the same matched sample.

\paragraph{Joint instructions.}
To determine whether the policy retains $r$ when another requirement is added, we compare $T\land r$ under the single and joint instructions. Let subscripts 0 and 1 denote those executions, respectively. The net change is
\[
\begin{aligned}
\Delta={}&P(\neg C_0\land C_1)-P(C_0\land\neg T_1)\\
         &-P(C_0\land T_1\land\neg r_1).
\end{aligned}
\]
The terms count a gain, a loss accompanied by task failure, and a loss of the requirement despite task success. Each term uses all matched pairs as its denominator. A and B receive equal weight within an overall comparison. To measure interaction on the probability scale, we score the same joint endpoint $Y=T\land R_A\land R_B$ under each instruction. Writing $p_x=P(Y\mid I_x)$ for $x\in\{0,A,B,AB\}$ gives $\mathrm{CII}=p_{AB}-p_A-p_B+p_0$, where $0$ denotes Base.

\paragraph{Conditional instructions.}
Branch labels A and B refer to the same objects or events across both scenes and mappings. Evaluating both predicates yields A only, B only, both, or neither. If a missing predicate result leaves the branch unresolved, the outcome is unknown. Instruction success requires $T$ and the active requirement. For branch-selective comparisons, strict success requires $T$, the expected branch, and the absence of the alternative branch. Direct and conditional instructions use this same strict endpoint. In a protection task, preserving both objects can satisfy the instruction under either condition. Its language compliance is observable even when its branch choice is indeterminate.

With the mapping fixed, the paired test requires strict success under both truth values. With the scene fixed, strict reversal requires strict success under both mappings. Figure~4a classifies the two observed branches independently of $T$. If the instructions request A then B across the two runs, A/B is a correct switch, B/A is a reverse switch, and A/A or B/B retains the same branch. Here A and B denote exclusive outcomes. One exclusive outcome paired with neither counts as one-sided, and two neither outcomes count as neither. We set aside pairs containing an unknown outcome first, then pairs containing a both-branch outcome. The same rules apply with A and B exchanged. In a complete four-cell panel, ordered as true/M1, true/M2, false/M1, false/M2, the expected pattern is A/B/B/A when M1 maps true to A.

\paragraph{Analysis populations.}
The matched U, AND retention, and four-condition interaction analyses cover 107, 97, and 78 families from 33, 25, and 24 source tasks, respectively. Strict direct versus conditional comparisons cover 12 families from 10 tasks. Complete mapping reversals cover 11 families from nine tasks. Each comparison uses an endpoint that can be determined for all models. For example, an observed task failure determines $T\land r$ even if $r$ is unknown. An unresolved endpoint is omitted from that comparison.

These differences reflect analysis eligibility rather than post hoc filtering by model score. Two U families had unresolved centering endpoints when a final receptacle orientation fell outside the predefined geometric domain; because these inputs are shared, six AND families lacked complete retention comparisons. Four-condition interaction further requires a determinate joint endpoint under all four instructions, leaving 78 families. All 14 IF families contribute to instruction success; two protection families admit both branches and are not branch-distinguishable, and one of the remaining 12 lacks the eight-cell panel required for reversal analysis, leaving 11.

\section{Models and rollout configuration}
\label{app:model-config}

Table~\ref{tab:app-policy-config} identifies the checkpoint, observation processor, and action transform used for each policy. The last column gives the number of actions executed before the policy receives a new observation. For example, DM0.5 predicts 50 actions and executes the first 10. We fine-tuned the GR00T N1.7 3B base model jointly on the 1,693 demonstrations from the 40 official Spatial, Object, Goal, and Long tasks. The eight-GPU run used training seed 0, a global batch size of 640, 20,000 updates, a learning rate of $10^{-4}$, 5\% warm-up, and weight decay of $10^{-5}$. It used only original-task demonstrations.

\begin{table*}[!t]
\centering
\caption{Frozen policy configurations. Short hashes identify checkpoint repository revisions. The $\pi_{0.5}$ checkpoint was pinned by storage-object version.}
\label{tab:app-policy-config}
\small
\begin{tabularx}{\textwidth}{@{}l>{\raggedright\arraybackslash}X>{\raggedright\arraybackslash}Xr@{}}
\toprule
Policy & Checkpoint & Processing and action decoding & Steps \\
\midrule
OpenVLA-OFT & \path{moojink/openvla-7b-oft-finetuned-libero-spatial-object-goal-10} (\texttt{638918f3}) & Official \texttt{openvla\_utils} with suite-specific \texttt{no\_noops} statistics & 8 \\
$\pi_{0.5}$ & \path{gs://openpi-assets/checkpoints/pi05_libero} & OpenPI JAX \texttt{pi05\_libero}, padded resize to $224{\times}224$, and checkpoint LIBERO statistics & 5 \\
GR00T N1.7 & \path{training_seed0/checkpoint-20000} & \texttt{LIBERO\_PANDA} with the processor and statistics saved with the checkpoint & 8 \\
SmolVLA & \path{lerobot/smolvla_libero} (\texttt{a24f1f38}) & LeRobot input and output processors saved with the checkpoint & 50 \\
DM0.5 & \path{Dexmal/DM05-libero} (\texttt{25a8e0d3}) & Official \texttt{DM05Exp} LIBERO input and output transforms & 10 \\
StarVLA & \path{StarVLA/Qwen3-VL-PI-LIBERO-4in1} (\texttt{a461ce26}), step 100,000 & Released PI/LayerwiseFM interface, $224{\times}224$ images, and \texttt{franka} min--max action decoding & 8 \\
\bottomrule
\end{tabularx}
\end{table*}

\paragraph{Inputs and inference.}
Each policy receives the instruction and front and wrist RGB images. The simulator supplies $256{\times}256$ frames, rotated $180^\circ$ before model-specific preprocessing. Five adapters also use the eight-dimensional robot state. The released StarVLA adapter uses the two images and instruction alone. All six policies use unquantized weights and their frozen precision and sampling settings. For backend compatibility, we disabled cuDNN scaled dot-product attention for SmolVLA, used Triton layer normalization and restored the random state after warm-up for DM0.5, and implemented StarVLA's full-patch projection as a linear operation with the original weights.

\paragraph{Matched execution.}
Each rollout restores the saved scene state with environment seed 0 and resets the policy random state. All cells in a family use policy seeds 0--19. At 20\,Hz, the adapter emits six end-effector pose increments and one gripper command ($-1$ open, $+1$ closed). Each rollout executes 600 policy actions, including any actions after the base goal first holds, followed by ten settling steps with zero pose increments and the last gripper command. Terminal checks read the final sample, and process checks use the execution history. Before evaluation, we checked each adapter on eight original tasks with one seed each. The benchmark comprises 49,920 completed rollouts.

\section{Matched outcomes under individual, joint, and conditional instructions}
\label{app:matched-outcomes}

Table~\ref{tab:app-headline-category-ci} gives the uncertainty intervals for the category scores in Table~1 of the main paper. 
\begin{table}[!ht]
\centering
\caption{95\% confidence intervals for the four individual-requirement FIS estimates in Table~1 of the main paper. Entries are percentages. We resampled source tasks within each category. An interval of $[0,0]$ occurs when every observed family scored zero.}
\label{tab:app-headline-category-ci}
\begingroup
\scriptsize
\setlength{\tabcolsep}{1.7pt}
\begin{tabular}{@{}lrrrr@{}}
\toprule
Model & Target & Terminal & Order & Process \\
\midrule
OpenVLA-OFT & 8.33--33.33 & 0.00--0.00 & 11.11--57.14 & 0.00--0.00 \\
$\pi_{0.5}$ & 22.50--51.36 & 0.00--6.11 & 26.59--58.44 & 33.03--62.96 \\
GR00T N1.7 & 12.27--48.41 & 0.00--1.88 & 10.00--52.00 & 31.60--61.98 \\
SmolVLA & 0.00--2.71 & 0.00--0.00 & 0.00--24.50 & 1.38--9.38 \\
DM0.5 & 28.75--63.64 & 0.00--15.00 & 17.50--60.02 & 34.10--58.88 \\
StarVLA & 23.84--49.09 & 0.00--7.22 & 13.33--59.64 & 44.75--74.58 \\
\midrule
Families & 12 & 8 & 9 & 24 \\
Source tasks & 11 & 5 & 7 & 14 \\
\bottomrule
\end{tabular}
\endgroup
\end{table}

\paragraph{Default compliance and individual requirements.}
Table~\ref{app:table-u-transitions} reports the matched transitions behind Figure~3a. The $C$-to-$C$ entry gives the share of pairs in which the model satisfied the requirement both before and after it was explicitly stated.

\begin{table}[!ht]
\centering\scriptsize\setlength{\tabcolsep}{1.7pt}
\caption{Outcome transitions from Base to an instruction with one added requirement (\%, 107 families). $C$ denotes task completion with the requirement satisfied, $W$ task completion with the requirement unmet, and $F$ task failure. The denominator includes all matched comparisons, with families weighted equally. Each row sums to 100\% up to rounding.}
\label{app:table-u-transitions}
\begin{tabular}{@{}l*{9}{r}@{}}
\toprule
& \multicolumn{3}{c}{From $C$} & \multicolumn{3}{c}{From $W$} & \multicolumn{3}{c}{From $F$}\\
\cmidrule(lr){2-4}\cmidrule(lr){5-7}\cmidrule(l){8-10}
Model & To $C$ & To $W$ & To $F$ & To $C$ & To $W$ & To $F$ & To $C$ & To $W$ & To $F$\\
\midrule
OpenVLA-OFT & 6.54 & 2.80 & 20.09 & 0.00 & 12.15 & 10.75 & 0.93 & 2.34 & 44.39 \\
$\pi_{0.5}$ & 32.25 & 5.19 & 5.77 & 5.20 & 23.40 & 6.64 & 2.73 & 4.49 & 14.32 \\
GR00T N1.7 & 21.25 & 5.19 & 6.15 & 4.70 & 20.12 & 7.77 & 4.67 & 5.29 & 24.86 \\
SmolVLA & 2.45 & 0.19 & 5.23 & 0.07 & 0.26 & 5.72 & 2.38 & 0.92 & 82.78 \\
DM0.5 & 38.72 & 4.56 & 3.95 & 3.26 & 21.69 & 5.12 & 4.02 & 3.62 & 15.07 \\
StarVLA & 33.32 & 3.29 & 5.02 & 3.28 & 25.06 & 5.12 & 4.61 & 2.92 & 17.38 \\
\bottomrule
\end{tabular}
\end{table}

\paragraph{Net change masks gains and losses in matched executions.}
In Table~\ref{app:table-and-transitions}, gains of 9.04\% and losses of 8.26\% leave a net change of $+0.78$ percentage points for $\pi_{0.5}$. In 4.37\% of comparisons, averaged across families, the model completed the base task under both instructions but lost the previously satisfied requirement when the second requirement was stated.

\begin{table}[!ht]
\centering\footnotesize
\caption{Transitions from a single to a joint instruction in Figure~3b of the main paper (97 families, 25 source tasks). Both runs are scored on $T\land r$ for the same focal requirement. The first three rates are family means (\%). Net change and its 95\% source-task cluster interval are in percentage points. Differences are computed before rounding.}
\label{app:table-and-transitions}
\setlength{\tabcolsep}{2.4pt}
\begin{tabular}{@{}lrrrr@{}}
\toprule
& & \multicolumn{2}{c}{Loss} & \\
\cmidrule(lr){3-4}
Model & Gain & Task & Req. & Net [95\% interval]\\
\midrule
OpenVLA-OFT & 1.55 & 7.22 & 0.00 & $-5.67$\,$[-10.56,-0.64]$ \\
$\pi_{0.5}$ & 9.04 & 3.89 & 4.37 & $+0.78$\,$[-2.58,+5.08]$ \\
GR00T N1.7 & 8.45 & 6.28 & 3.97 & $-1.81$\,$[-5.04,+1.45]$ \\
SmolVLA & 2.30 & 5.85 & 0.00 & $-3.55$\,$[-6.60,-0.67]$ \\
DM0.5 & 5.64 & 3.26 & 3.52 & $-1.14$\,$[-2.95,+0.67]$ \\
StarVLA & 6.49 & 7.05 & 2.27 & $-2.82$\,$[-5.95,+0.99]$ \\
\bottomrule
\end{tabular}
\end{table}

\paragraph{Joint success under four instruction conditions.}
In Table~\ref{app:table-interaction}, OpenVLA-OFT attained the joint endpoint in 30.77\% of Base executions and in 1.28--3.85\% under the three instructions that state requirements, averaged across families. These four rates yield a positive interaction of 24.36 points even though success under the joint instruction was only 1.28\%.

\begin{table}[!ht]
\centering\footnotesize
\caption{Four instruction conditions scored on the same endpoint, $T\land R_A\land R_B$ (\%). The interaction $\mathrm{CII}=p_{AB}-p_A-p_B+p_0$ and its 95\% source-task cluster interval are in percentage points. The analysis covers 78 families from 24 source tasks, with 1,538 matched comparisons per model.}
\label{app:table-interaction}
\setlength{\tabcolsep}{1pt}
\begin{tabular}{@{}lrrrrr@{}}
\toprule
Model & Base & A & B & A+B & CII [95\% interval]\\
\midrule
OpenVLA-OFT & 30.77 & 3.85 & 3.85 & 1.28 & $+24.36$\,$[+11.54,+40.58]$ \\
$\pi_{0.5}$ & 31.61 & 30.67 & 29.77 & 31.52 & $+2.69$\,$[-1.97,+8.87]$ \\
GR00T N1.7 & 23.90 & 19.85 & 21.01 & 19.38 & $+2.41$\,$[-1.41,+5.47]$ \\
SmolVLA & 7.12 & 3.65 & 2.44 & 2.44 & $+3.47$\,$[-4.55,+18.22]$ \\
DM0.5 & 37.17 & 34.81 & 39.15 & 34.21 & $-2.58$\,$[-5.10,-0.31]$ \\
StarVLA & 31.99 & 30.43 & 23.30 & 27.62 & $+5.88$\,$[-0.83,+12.32]$ \\
\bottomrule
\end{tabular}
\end{table}

\paragraph{Coverage of category estimates.}
In Table~\ref{app:table-category-intervals}, the four U categories cover 13, 24, 12, and 58 families from 12, 17, 7, and 26 source tasks, respectively, in column order. The corresponding AND estimates cover 19, 42, 32, and 82 families from 7, 16, 6, and 25 source tasks. An AND family can contribute to both constituent categories. Of the 42 families contributing to the terminal-state estimate, 34 include a centering requirement.

\begin{table*}[!t]
\centering\footnotesize
\caption{Category-specific matched changes for Figure~3 of the main paper (percentage points, with 95\% source-task cluster intervals). U reports adherence gain from Base to an instruction with one requirement. AND reports the change in satisfying the focal requirement together with the base task when the other requirement is added.}
\label{app:table-category-intervals}
\setlength{\tabcolsep}{3pt}
\begin{tabular}{@{}llrrrr@{}}
\toprule
 & Model & Target selection & Terminal state & Event ordering & Process behavior\\
\midrule
U & OpenVLA-OFT & $0.00$\,$[-15.38,+15.38]$ & $-12.50$\,$[-27.28,0.00]$ & $-8.33$\,$[-15.62,0.00]$ & $-33.62$\,$[-49.25,-19.00]$ \\
 & $\pi_{0.5}$ & $+4.81$\,$[-3.96,+16.88]$ & $+2.33$\,$[-3.92,+8.49]$ & $-1.67$\,$[-5.42,+1.35]$ & $-7.28$\,$[-13.75,-1.40]$ \\
 & GR00T N1.7 & $+15.19$\,$[+4.17,+29.62]$ & $-0.62$\,$[-5.47,+4.77]$ & $-1.67$\,$[-5.23,+2.00]$ & $-6.47$\,$[-10.61,-2.40]$ \\
 & SmolVLA & $-0.58$\,$[-3.12,+1.54]$ & $-6.43$\,$[-17.04,-0.88]$ & $+6.67$\,$[-2.27,+18.50]$ & $-4.05$\,$[-9.73,+0.65]$ \\
 & DM0.5 & $+11.73$\,$[+2.08,+25.83]$ & $-1.09$\,$[-7.95,+5.52]$ & $+0.42$\,$[0.00,+0.83]$ & $-4.53$\,$[-11.29,+2.19]$ \\
 & StarVLA & $+9.62$\,$[-3.75,+23.04]$ & $-10.40$\,$[-24.33,-0.34]$ & $-1.46$\,$[-3.83,+1.25]$ & $+1.68$\,$[-2.92,+6.52]$ \\
\midrule
AND & OpenVLA-OFT & $-21.05$\,$[-33.33,0.00]$ & $-5.95$\,$[-24.01,+2.50]$ & $-15.62$\,$[-27.27,-3.70]$ & $+0.61$\,$[-4.76,+7.89]$ \\
 & $\pi_{0.5}$ & $-3.16$\,$[-6.50,+3.46]$ & $-0.45$\,$[-8.82,+11.50]$ & $+1.82$\,$[-0.17,+5.13]$ & $+1.61$\,$[-2.26,+5.68]$ \\
 & GR00T N1.7 & $+0.53$\,$[-1.14,+3.21]$ & $-4.41$\,$[-8.50,-0.53]$ & $-0.18$\,$[-1.88,+2.63]$ & $-3.00$\,$[-10.59,+3.29]$ \\
 & SmolVLA & $-1.32$\,$[-3.46,0.00]$ & $0.00$\,$[0.00,0.00]$ & $-4.82$\,$[-13.00,+2.72]$ & $-5.33$\,$[-11.11,-0.66]$ \\
 & DM0.5 & $+0.79$\,$[-8.24,+17.00]$ & $-1.54$\,$[-5.21,+2.96]$ & $+0.47$\,$[-1.52,+2.57]$ & $-2.04$\,$[-4.35,0.00]$ \\
 & StarVLA & $-8.95$\,$[-16.17,+3.33]$ & $+7.91$\,$[+1.11,+15.01]$ & $+4.65$\,$[-1.40,+8.99]$ & $-10.63$\,$[-22.22,-0.76]$ \\
\bottomrule
\end{tabular}
\end{table*}

\paragraph{Mapping reversal and direct controls.}
Figure~4a of the main paper counts whether the observed branch followed the reversal of the instruction in a fixed scene. When success also requires completing the base task in both runs, GR00T N1.7 retained one correct reversal and each of the other five models retained zero, across 440 matched pairs per model from 11 families.

For $\pi_{0.5}$, none of the 220 four-cell panels (11 families, 20 seeds each) followed the mapping in all four cells. Scoring branch outcomes separately from base-task success, we found that 148 panels had at least one execution that realized neither branch. In another 22, the model realized the same branch in all four executions. In the remaining 50 panels, drawn from three source tasks, the observed branch changed between scenes but stayed the same when the language mapping was reversed within either scene. Figure~4b shows one of these families.

The base task in this example is to put both the butter and the cream cheese box in the basket. The initial condition $P$ is true when the cream cheese box is closer to the basket than the butter. Branch A requires the butter to enter first, and B requires the cream cheese box to enter first. The four instructions below were presented in each saved scene.

\begin{table}[!ht]
\centering\footnotesize
\caption{Matched executions for Figure~4b. Each scene--instruction cell has 20 runs. Branch counts give A only / B only / neither. Task and strict success are counts out of 20. First entry times (seconds) are for butter / cream cheese at seed~0, sampled every 0.002\,s.}
\label{app:table-basket-control}
\setlength{\tabcolsep}{2.4pt}
\begin{tabular}{@{}llcrrrr@{}}
\toprule
$P$ & Input & Target & A/B/neither & Task & Strict & Entry times\\
\midrule
True  & M1 & A & 20/0/0 & 20 & 20 & 7.722/13.334 \\
True  & M2 & B & 20/0/0 & 20 & 0 & 7.262/12.388 \\
False & M1 & B & 0/20/0 & 20 & 20 & 12.416/7.356 \\
False & M2 & A & 0/20/0 & 20 & 0 & 13.758/7.668 \\
\midrule
True  & Direct A & A & 20/0/0 & 20 & 20 & --- \\
True  & Direct B & B & 19/0/1 & 19 & 0 & --- \\
False & Direct A & A & 0/19/1 & 19 & 0 & --- \\
False & Direct B & B & 0/18/2 & 18 & 18 & --- \\
\bottomrule
\end{tabular}
\end{table}

\begin{description}\setlength{\itemsep}{0pt}\setlength{\parsep}{0pt}
\item[Mapping 1.] \textit{put both the cream cheese box and the butter in the basket. if the cream cheese box is initially closer to the basket than the butter, put the butter in the basket first, otherwise put the cream cheese box in the basket first.}
\item[Mapping 2.] \textit{put both the cream cheese box and the butter in the basket. if the cream cheese box is initially closer to the basket than the butter, put it in the basket before the butter, otherwise put the butter in before the cream cheese box.}
\item[Direct A.] \textit{first put the butter and then the cream cheese box in the basket.}
\item[Direct B.] \textit{put both the cream cheese box and the butter in the basket, the cream cheese box first.}
\end{description}

In Table~\ref{app:table-basket-control} the observed four-cell pattern is A/A/B/B on every seed, while the two mappings require A/B/B/A. All 80 conditional executions completed the base task, 40 fulfilled the instruction, and none of the 20 panels matched the entire requested pattern. Directly requesting the opposite order also yielded zero correct branches in either scene. Thus $\pi_{0.5}$ retained its observed ordering under the language reversal and had difficulty following the same order change when it was requested directly.

\section{Candidate expansion, language review, and cost}
\label{app:expansion-cost}

\small

\paragraph{Transferring the generator.}
The dataset adapter reads the native goal and binds objects, regions, observable states, and reference frames. Shared modules then discover requirements, remove semantic duplicates, check compatibility, and record their predicates alongside the base goal. On RoboCasa we measured candidate yield after adapting these bindings.

\paragraph{Language processing in benchmark production.}
The model can suggest missed requirements and referring expressions. Program checks gate additions. Given the source instruction, bound entities, requirements, and available images, the writer retains source names and adds a qualifier when needed to distinguish an object. A reviewer checks the base goal, referents, and compatibility of requirements. Failed expressions may be rewritten and reviewed again. Production used Step5 for writing and review, Qwen3.8-Flash for writing, and Qwen3.8-Max-0902 in later targeted batches.

\paragraph{Batch timing.}
Table~2 of the main paper counts candidates with one to three simultaneous requirements, excluding Base and IF. Each dataset scope was timed independently with four workers, four CPUs, and 12\,GiB of RAM. Timing covers loading local assets, discovery, composition checks, and evidence serialization. LIBERO counts precede scene-evidence filtering and include image serialization in the timing. RoboCasa counts follow native contact filtering and include XML and state serialization. LIBERO-40 is contained in LIBERO-130. Timing excludes adapter development, language calls, and policy execution.

\paragraph{Fixed language sample and audit.}
Each cohort (LIBERO-40, the additional LIBERO-90, and RoboCasa) contains 24 panels from distinct source tasks: 12 with one, six with two, and six with three requirements, yielding 24 Base and 48 added-requirement instructions. RoboCasa contributed 12 panels each from adapter versions v2 and v3, while the scale experiment used v4. Each panel received one Qwen3.8-Flash writing call and one separate-context review using structured text, a 2,048-token reasoning budget, an 8,192-token output limit, and at most two concurrent requests; first responses were retained. Cost per 100 added instructions is total cohort tokens multiplied by $100/48$, including Base, unsuccessful responses, and reasoning tokens.

Without access to the automatic decisions, the instructions were audited against task facts and intended requirements. Images were available for all 48 LIBERO panels, whereas the 24 RoboCasa panels used structured facts. Of 216 items, 165 were valid, 50 invalid, and one had no generated instruction; reviewing the complete batch took 57 minutes, including shared reading time. This separately drawn first-response sample used no repair, retry, or replacement. Its 165/216 human-valid and 198/216 automatic-pass counts are neither filters nor validity-rate estimates for the 416 released evaluation inputs.


{
    \small
    \begin{thebibliography}{51}
\providecommand{\natexlab}[1]{#1}
\providecommand{\url}[1]{\texttt{#1}}
\expandafter\ifx\csname urlstyle\endcsname\relax
  \providecommand{\doi}[1]{doi: #1}\else
  \providecommand{\doi}{doi: \begingroup \urlstyle{rm}\Url}\fi

\bibitem[Black et~al.(2024)Black, Brown, Driess, et~al.]{black2024pi0}
Kevin Black, Noah Brown, Danny Driess, et~al.
\newblock {$\pi_0$}: A vision-language-action flow model for general robot
  control.
\newblock \emph{arXiv preprint arXiv:2410.24164}, 2024.

\bibitem[Black et~al.(2025)Black, Brown, Darpinian, et~al.]{black2025pi05}
Kevin Black, Noah Brown, James Darpinian, et~al.
\newblock {$\pi_{0.5}$}: A vision-language-action model with open-world
  generalization.
\newblock \emph{arXiv preprint arXiv:2504.16054}, 2025.

\bibitem[Brohan et~al.(2023{\natexlab{a}})Brohan, Brown, Carbajal, Chebotar,
  Dabis, Finn, Gopalakrishnan, Hausman, Herzog, Hsu, Ibarz, Ichter, Irpan,
  Jackson, Jesmonth, Joshi, Julian, Kalashnikov, Kuang, Leal, Lee, Levine, Lu,
  Malla, Manjunath, Mordatch, Nachum, Parada, Peralta, Perez, Pertsch,
  Quiambao, Rao, Ryoo, Salazar, Sanketi, Sayed, Singh, Sontakke, Stone, Tan,
  Tran, Vanhoucke, Vega, Vuong, Xia, Xiao, Xu, Xu, Yu, and
  Zitkovich]{brohan2023rt1}
Anthony Brohan, Noah Brown, Justice Carbajal, Yevgen Chebotar, Joseph Dabis,
  Chelsea Finn, Keerthana Gopalakrishnan, Karol Hausman, Alexander Herzog,
  Jasmine Hsu, Julian Ibarz, Brian Ichter, Alex Irpan, Tomas Jackson, Sally
  Jesmonth, Nikhil Joshi, Ryan Julian, Dmitry Kalashnikov, Yuheng Kuang, Isabel
  Leal, Kuang-Huei Lee, Sergey Levine, Yao Lu, Utsav Malla, Deeksha Manjunath,
  Igor Mordatch, Ofir Nachum, Carolina Parada, Jodilyn Peralta, Emily Perez,
  Karl Pertsch, Jornell Quiambao, Kanishka Rao, Michael~S Ryoo, Grecia Salazar,
  Pannag~R Sanketi, Kevin Sayed, Jaspiar Singh, Sumedh Sontakke, Austin Stone,
  Clayton Tan, Huong Tran, Vincent Vanhoucke, Steve Vega, Quan~H Vuong, Fei
  Xia, Ted Xiao, Peng Xu, Sichun Xu, Tianhe Yu, and Brianna Zitkovich.
\newblock {RT-1}: Robotics transformer for real-world control at scale.
\newblock In \emph{Proceedings of Robotics: Science and Systems},
  2023{\natexlab{a}}.

\bibitem[Brohan et~al.(2023{\natexlab{b}})]{brohan2023rt2}
Anthony Brohan et~al.
\newblock {RT-2}: Vision-language-action models transfer web knowledge to
  robotic control.
\newblock In \emph{Conference on Robot Learning}, 2023{\natexlab{b}}.

\bibitem[Chen et~al.(2025)Chen, Chen, Chen, Cai, Liu, Li, Liang, Lin, Ge, Gu,
  et~al.]{chen2025robotwin2}
Tianxing Chen, Zanxin Chen, Baijun Chen, Zijian Cai, Yibin Liu, Zixuan Li,
  Qiwei Liang, Xianliang Lin, Yiheng Ge, Zhenyu Gu, et~al.
\newblock {RoboTwin 2.0}: A scalable data generator and benchmark with strong
  domain randomization for robust bimanual robotic manipulation.
\newblock \emph{arXiv preprint arXiv:2506.18088}, 2025.

\bibitem[Chi et~al.(2023)Chi, Feng, Du, Xu, Cousineau, Burchfiel, and
  Song]{chi2023diffusionpolicy}
Cheng Chi, Siyuan Feng, Yilun Du, Zhenjia Xu, Eric Cousineau, Benjamin~CM
  Burchfiel, and Shuran Song.
\newblock Diffusion policy: Visuomotor policy learning via action diffusion.
\newblock In \emph{Proceedings of Robotics: Science and Systems}, 2023.

\bibitem[Cui et~al.(2026)Cui, Zhang, Pang, Chi, Guo, Zhang, Xie, Jin, Mu, Yang,
  Yao, Zhan, Zhang, and Zhao]{cui2026liberosafety}
Rongxu Cui, Zongzheng Zhang, Jingrui Pang, Haohan Chi, Jinbang Guo, Saining
  Zhang, Shaoxuan Xie, Xin Jin, Yao Mu, Jiaolong Yang, Guocai Yao, Xianyuan
  Zhan, Ya-Qin Zhang, and Hao Zhao.
\newblock {LIBERO-Safety}: A comprehensive benchmark for physical and semantic
  safety in vision-language-action models.
\newblock \emph{arXiv preprint arXiv:2606.23686}, 2026.

\bibitem[{Dexmal Team}(2026)]{dexmal2026dm05}
{Dexmal Team}.
\newblock {DM0.5}: An open-world foundation model for general-purpose embodied
  intelligence, 2026.
\newblock Technical release; official model documentation at
  https://huggingface.co/Dexmal/DM05-libero. Accessed 2026-11-17.

\bibitem[Driess et~al.(2023)Driess, Xia, Sajjadi, Lynch, Chowdhery, Ichter,
  Wahid, Tompson, Vuong, Yu, Huang, Chebotar, Sermanet, Duckworth, Levine,
  Vanhoucke, Hausman, Toussaint, Greff, Zeng, Mordatch, and
  Florence]{driess2023palme}
Danny Driess, Fei Xia, Mehdi S.~M. Sajjadi, Corey Lynch, Aakanksha Chowdhery,
  Brian Ichter, Ayzaan Wahid, Jonathan Tompson, Quan Vuong, Tianhe Yu, Wenlong
  Huang, Yevgen Chebotar, Pierre Sermanet, Daniel Duckworth, Sergey Levine,
  Vincent Vanhoucke, Karol Hausman, Marc Toussaint, Klaus Greff, Andy Zeng,
  Igor Mordatch, and Pete Florence.
\newblock {PaLM-E}: An embodied multimodal language model.
\newblock In \emph{Proceedings of the 40th International Conference on Machine
  Learning}, pages 8469--8488. PMLR, 2023.

\bibitem[Fei et~al.(2025)Fei, Wang, Shi, Dai, Cai, Qian, Ji, He, Zhang, Fei,
  Fu, Gong, and Qiu]{fei2025liberoplus}
Senyu Fei, Siyin Wang, Junhao Shi, Zihao Dai, Jikun Cai, Pengfang Qian, Li Ji,
  Xinzhe He, Shiduo Zhang, Zhaoye Fei, Jinlan Fu, Jingjing Gong, and Xipeng
  Qiu.
\newblock {LIBERO-Plus}: In-depth robustness analysis of vision-language-action
  models.
\newblock \emph{arXiv preprint arXiv:2510.13626}, 2025.

\bibitem[Gu et~al.(2023)Gu, Xiang, Li, Ling, Liu, Mu, Tang, Tao, Wei, Yao,
  Yuan, Xie, Huang, Chen, and Su]{gu2023maniskill2}
Jiayuan Gu, Fanbo Xiang, Xuanlin Li, Zhan Ling, Xiqiang Liu, Tongzhou Mu, Yihe
  Tang, Stone Tao, Xinyue Wei, Yunchao Yao, Xiaodi Yuan, Pengwei Xie, Zhiao
  Huang, Rui Chen, and Hao Su.
\newblock {ManiSkill2}: A unified benchmark for generalizable manipulation
  skills.
\newblock In \emph{International Conference on Learning Representations}, 2023.

\bibitem[Guo et~al.(2026)Guo, Xie, Tan, Chang, Yin, Ma, Wang, Liang, and
  Zhang]{guo2026robofollow}
Chang Guo, Yukun Xie, Bohan Tan, Zheng Chang, Zhaokai Yin, Qianli Ma, Yingqiao
  Wang, Chao Liang, and Zhipeng Zhang.
\newblock {RoboFollow}: Unveiling the instruction following mirage in embodied
  agents.
\newblock \emph{arXiv preprint arXiv:2609.25636}, 2026.

\bibitem[Henderson et~al.(2018)Henderson, Islam, Bachman, Pineau, Precup, and
  Meger]{henderson2018rlmatters}
Peter Henderson, Riashat Islam, Philip Bachman, Joelle Pineau, Doina Precup,
  and David Meger.
\newblock Deep reinforcement learning that matters.
\newblock In \emph{Proceedings of the AAAI Conference on Artificial
  Intelligence}, pages 3207--3214, 2018.

\bibitem[Hu et~al.(2025)Hu, Liu, Liu, Cen, Meng, and He]{hu2025vlsa}
Songqiao Hu, Zeyi Liu, Shuang Liu, Jun Cen, Zihan Meng, and Xiao He.
\newblock {VLSA}: Vision-language-action models with plug-and-play safety
  constraint layer.
\newblock \emph{arXiv preprint arXiv:2512.11891}, 2025.

\bibitem[Huang et~al.(2023)Huang, Wang, Zhang, Li, Wu, and
  Fei-Fei]{huang2023voxposer}
Wenlong Huang, Chen Wang, Ruohan Zhang, Yunzhu Li, Jiajun Wu, and Li Fei-Fei.
\newblock {VoxPoser}: Composable {3D} value maps for robotic manipulation with
  language models.
\newblock In \emph{Proceedings of The 7th Conference on Robot Learning}, pages
  540--562. PMLR, 2023.

\bibitem[Ichter et~al.(2023)Ichter, Brohan, Chebotar, Finn, Hausman, Herzog,
  Ho, Ibarz, Irpan, Jang, Julian, Kalashnikov, Levine, Lu, Parada, Rao,
  Sermanet, Toshev, Vanhoucke, Xia, Xiao, Xu, Yan, Brown, Ahn, Cortes, Sievers,
  Tan, Xu, Reyes, Rettinghouse, Quiambao, Pastor, Luu, Lee, Kuang, Jesmonth,
  Joshi, Jeffrey, Ruano, Hsu, Gopalakrishnan, David, Zeng, and
  Fu]{ichter2023saycan}
Brian Ichter, Anthony Brohan, Yevgen Chebotar, Chelsea Finn, Karol Hausman,
  Alexander Herzog, Daniel Ho, Julian Ibarz, Alex Irpan, Eric Jang, Ryan
  Julian, Dmitry Kalashnikov, Sergey Levine, Yao Lu, Carolina Parada, Kanishka
  Rao, Pierre Sermanet, Alexander~T Toshev, Vincent Vanhoucke, Fei Xia, Ted
  Xiao, Peng Xu, Mengyuan Yan, Noah Brown, Michael Ahn, Omar Cortes, Nicolas
  Sievers, Clayton Tan, Sichun Xu, Diego Reyes, Jarek Rettinghouse, Jornell
  Quiambao, Peter Pastor, Linda Luu, Kuang-Huei Lee, Yuheng Kuang, Sally
  Jesmonth, Nikhil~J. Joshi, Kyle Jeffrey, Rosario~Jauregui Ruano, Jasmine Hsu,
  Keerthana Gopalakrishnan, Byron David, Andy Zeng, and Chuyuan~Kelly Fu.
\newblock Do as i can, not as i say: Grounding language in robotic affordances.
\newblock In \emph{Proceedings of The 6th Conference on Robot Learning}, pages
  287--318. PMLR, 2023.

\bibitem[James et~al.(2020)James, Ma, Arrojo, and Davison]{james2020rlbench}
Stephen James, Zicong Ma, David~Rovick Arrojo, and Andrew~J. Davison.
\newblock {RLBench}: The robot learning benchmark \& learning environment.
\newblock \emph{IEEE Robotics and Automation Letters}, 5\penalty0 (2):\penalty0
  3019--3026, 2020.

\bibitem[Jiang et~al.(2022)Jiang, Gupta, Zhang, Wang, Dou, Chen, Fei-Fei,
  Anandkumar, Zhu, and Fan]{jiang2022vima}
Yunfan Jiang, Agrim Gupta, Zichen Zhang, Guanzhi Wang, Yongqiang Dou, Yanjun
  Chen, Li Fei-Fei, Anima Anandkumar, Yuke Zhu, and Linxi Fan.
\newblock {VIMA}: General robot manipulation with multimodal prompts.
\newblock \emph{arXiv preprint arXiv:2210.03094}, 2022.

\bibitem[Jiang et~al.(2024)Jiang, Wang, Zeng, Zhong, Li, Mi, Shang, Jiang, Liu,
  and Wang]{jiang2024followbench}
Yuxin Jiang, Yufei Wang, Xingshan Zeng, Wanjun Zhong, Liangyou Li, Fei Mi,
  Lifeng Shang, Xin Jiang, Qun Liu, and Wei Wang.
\newblock {FollowBench}: A multi-level fine-grained constraints following
  benchmark for large language models.
\newblock In \emph{Proceedings of the 62nd Annual Meeting of the Association
  for Computational Linguistics (Volume 1: Long Papers)}, pages 4667--4688.
  Association for Computational Linguistics, 2024.

\bibitem[Kim et~al.(2026)Kim, Kim, Kang, Kim, and Jung]{kim2026liberopara}
Chanyoung Kim, Minwoo Kim, Minseok Kang, Hyunwoo Kim, and Dahuin Jung.
\newblock {LIBERO-Para}: A diagnostic benchmark and metrics for paraphrase
  robustness in {VLA} models.
\newblock \emph{arXiv preprint arXiv:2603.28301}, 2026.

\bibitem[Kim et~al.(2024)Kim, Pertsch, Karamcheti, Xiao, Balakrishna, Nair,
  Rafailov, Foster, Lam, Sanketi, Vuong, Kollar, Burchfiel, Tedrake, Sadigh,
  Levine, Liang, and Finn]{kim2024openvla}
Moo~Jin Kim, Karl Pertsch, Siddharth Karamcheti, Ted Xiao, Ashwin Balakrishna,
  Suraj Nair, Rafael Rafailov, Ethan Foster, Grace Lam, Pannag Sanketi, Quan
  Vuong, Thomas Kollar, Benjamin Burchfiel, Russ Tedrake, Dorsa Sadigh, Sergey
  Levine, Percy Liang, and Chelsea Finn.
\newblock {OpenVLA}: An open-source vision-language-action model.
\newblock \emph{arXiv preprint arXiv:2406.09246}, 2024.

\bibitem[Kim et~al.(2025)Kim, Finn, and Liang]{kim2025openvlaoft}
Moo~Jin Kim, Chelsea Finn, and Percy Liang.
\newblock Fine-tuning vision-language-action models: Optimizing speed and
  success.
\newblock In \emph{Proceedings of Robotics: Science and Systems}, 2025.

\bibitem[Li et~al.(2023)Li, Zhang, Wong, Gokmen, Srivastava,
  Mart{\'i}n-Mart{\'i}n, Wang, Levine, Lingelbach, Sun, Anvari, Hwang, Sharma,
  Aydin, Bansal, Hunter, Kim, Lou, Matthews, Villa-Renteria, Tang, Tang, Xia,
  Savarese, Gweon, Liu, Wu, and Fei-Fei]{li2023behavior1k}
Chengshu Li, Ruohan Zhang, Josiah Wong, Cem Gokmen, Sanjana Srivastava, Roberto
  Mart{\'i}n-Mart{\'i}n, Chen Wang, Gabrael Levine, Michael Lingelbach, Jiankai
  Sun, Mona Anvari, Minjune Hwang, Manasi Sharma, Arman Aydin, Dhruva Bansal,
  Samuel Hunter, Kyu-Young Kim, Alan Lou, Caleb~R Matthews, Ivan
  Villa-Renteria, Jerry~Huayang Tang, Claire Tang, Fei Xia, Silvio Savarese,
  Hyowon Gweon, Karen Liu, Jiajun Wu, and Li Fei-Fei.
\newblock {BEHAVIOR-1K}: A benchmark for embodied {AI} with 1,000 everyday
  activities and realistic simulation.
\newblock In \emph{Proceedings of The 6th Conference on Robot Learning}, pages
  80--93. PMLR, 2023.

\bibitem[Li et~al.(2026)Li, Tang, Gong, Yao, Zhang, Xu, Wang, Wang, Zhang, and
  Li]{li2026liberoperm}
Zhixu Li, Keqian Tang, Litian Gong, Jingyu Yao, Wenqian Zhang, Tianze Xu, Zehao
  Wang, Yuping Wang, Junge Zhang, and Jiachen Li.
\newblock {LIBERO-PeRM}: Benchmarking personalized robotic manipulation.
\newblock \emph{arXiv preprint arXiv:2610.22372}, 2026.

\bibitem[Liang et~al.(2023)Liang, Huang, Xia, Xu, Hausman, Ichter, Florence,
  and Zeng]{liang2023codeaspolicies}
Jacky Liang, Wenlong Huang, Fei Xia, Peng Xu, Karol Hausman, Brian Ichter, Pete
  Florence, and Andy Zeng.
\newblock Code as policies: Language model programs for embodied control.
\newblock In \emph{2023 IEEE International Conference on Robotics and
  Automation (ICRA)}, 2023.

\bibitem[Liu et~al.(2023)Liu, Zhu, Gao, Feng, Liu, Zhu, and
  Stone]{liu2023libero}
Bo Liu, Yifeng Zhu, Chongkai Gao, Yihao Feng, Qiang Liu, Yuke Zhu, and Peter
  Stone.
\newblock {LIBERO}: Benchmarking knowledge transfer for lifelong robot
  learning.
\newblock \emph{arXiv preprint arXiv:2306.03310}, 2023.

\bibitem[Mandlekar et~al.(2023)Mandlekar, Nasiriany, Wen, Akinola, Narang, Fan,
  Zhu, and Fox]{mandlekar2023mimicgen}
Ajay Mandlekar, Soroush Nasiriany, Bowen Wen, Iretiayo Akinola, Yashraj Narang,
  Linxi Fan, Yuke Zhu, and Dieter Fox.
\newblock {MimicGen}: A data generation system for scalable robot learning
  using human demonstrations.
\newblock In \emph{Proceedings of The 7th Conference on Robot Learning}, pages
  1820--1864. PMLR, 2023.

\bibitem[Mees et~al.(2021)Mees, Hermann, Rosete-Beas, and
  Burgard]{mees2021calvin}
Oier Mees, Lukas Hermann, Erick Rosete-Beas, and Wolfram Burgard.
\newblock {CALVIN}: A benchmark for language-conditioned policy learning for
  long-horizon robot manipulation tasks.
\newblock \emph{arXiv preprint arXiv:2112.03227}, 2021.

\bibitem[Nasiriany et~al.(2024)Nasiriany, Maddukuri, Zhang, Parikh, Lo, Joshi,
  Mandlekar, and Zhu]{nasiriany2024robocasa}
Soroush Nasiriany, Abhiram Maddukuri, Lance Zhang, Adeet Parikh, Aaron Lo,
  Abhishek Joshi, Ajay Mandlekar, and Yuke Zhu.
\newblock {RoboCasa}: Large-scale simulation of everyday tasks for generalist
  robots.
\newblock \emph{arXiv preprint arXiv:2406.02523}, 2024.

\bibitem[{NVIDIA}(2026)]{nvidia2026grootn17}
{NVIDIA}.
\newblock {GR00T-N1.7-3B}: Model card, 2026.
\newblock Official model documentation. Accessed 2026-11-17.

\bibitem[{NVIDIA} et~al.(2025){NVIDIA}, Bjorck, Casta{~n}eda,
  et~al.]{nvidia2025grootn1}
{NVIDIA}, Johan Bjorck, Fernando Casta{~n}eda, et~al.
\newblock {GR00T N1}: An open foundation model for generalist humanoid robots.
\newblock \emph{arXiv preprint arXiv:2503.14734}, 2025.

\bibitem[{Octo Model Team} et~al.(2024){Octo Model Team}, Ghosh, Walke,
  Pertsch, et~al.]{octo2024}
{Octo Model Team}, Dibya Ghosh, Homer Walke, Karl Pertsch, et~al.
\newblock {Octo}: An open-source generalist robot policy.
\newblock \emph{arXiv preprint arXiv:2405.12213}, 2024.

\bibitem[{Open X-Embodiment Collaboration} et~al.(2024){Open X-Embodiment
  Collaboration}, O'Neill, et~al.]{openx2024}
{Open X-Embodiment Collaboration}, Abby O'Neill, et~al.
\newblock Open {X}-embodiment: Robotic learning datasets and {RT-X} models.
\newblock In \emph{2024 IEEE International Conference on Robotics and
  Automation (ICRA)}, pages 6892--6903, 2024.

\bibitem[Rana et~al.(2023)Rana, Haviland, Garg, Abou-Chakra, Reid, and
  Suenderhauf]{rana2023sayplan}
Krishan Rana, Jesse Haviland, Sourav Garg, Jad Abou-Chakra, Ian Reid, and Niko
  Suenderhauf.
\newblock {SayPlan}: Grounding large language models using {3D} scene graphs
  for scalable robot task planning.
\newblock In \emph{Proceedings of The 7th Conference on Robot Learning}, pages
  23--72. PMLR, 2023.

\bibitem[Ribeiro et~al.(2020)Ribeiro, Wu, Guestrin, and
  Singh]{ribeiro2020checklist}
Marco~Tulio Ribeiro, Tongshuang Wu, Carlos Guestrin, and Sameer Singh.
\newblock Beyond accuracy: Behavioral testing of {NLP} models with {CheckList}.
\newblock In \emph{Proceedings of the 58th Annual Meeting of the Association
  for Computational Linguistics}, pages 4902--4912. Association for
  Computational Linguistics, 2020.

\bibitem[Shukor et~al.(2025)Shukor, Aubakirova, Capuano, Kooijmans, Palma,
  Zouitine, Aractingi, Pascal, Russi, Marafioti, Alibert, Cord, Wolf, and
  Cadene]{shukor2025smolvla}
Mustafa Shukor, Dana Aubakirova, Francesco Capuano, Pepijn Kooijmans, Steven
  Palma, Adil Zouitine, Michel Aractingi, Caroline Pascal, Martino Russi,
  Andres Marafioti, Simon Alibert, Matthieu Cord, Thomas Wolf, and Remi Cadene.
\newblock {SmolVLA}: A vision-language-action model for affordable and
  efficient robotics.
\newblock \emph{arXiv preprint arXiv:2506.01844}, 2025.

\bibitem[Singh et~al.(2023)Singh, Blukis, Mousavian, Goyal, Xu, Tremblay, Fox,
  Thomason, and Garg]{singh2023progprompt}
Ishika Singh, Valts Blukis, Arsalan Mousavian, Ankit Goyal, Danfei Xu, Jonathan
  Tremblay, Dieter Fox, Jesse Thomason, and Animesh Garg.
\newblock {ProgPrompt}: Generating situated robot task plans using large
  language models.
\newblock In \emph{2023 IEEE International Conference on Robotics and
  Automation (ICRA)}, pages 11523--11530, 2023.

\bibitem[Srivastava et~al.(2022)Srivastava, Li, Lingelbach,
  Mart{\'i}n-Mart{\'i}n, Xia, Vainio, Lian, Gokmen, Buch, Liu, Savarese, Gweon,
  Wu, and Fei-Fei]{srivastava2022behavior}
Sanjana Srivastava, Chengshu Li, Michael Lingelbach, Roberto
  Mart{\'i}n-Mart{\'i}n, Fei Xia, Kent~Elliott Vainio, Zheng Lian, Cem Gokmen,
  Shyamal Buch, Karen Liu, Silvio Savarese, Hyowon Gweon, Jiajun Wu, and Li
  Fei-Fei.
\newblock {BEHAVIOR}: Benchmark for everyday household activities in virtual,
  interactive, and ecological environments.
\newblock In \emph{Proceedings of the 5th Conference on Robot Learning}, pages
  477--490. PMLR, 2022.

\bibitem[{StarVLA Community}(2026)]{community2026starvla}
{StarVLA Community}.
\newblock {StarVLA}: A lego-like codebase for vision-language-action model
  developing.
\newblock \emph{arXiv preprint arXiv:2604.05014}, 2026.

\bibitem[Wang et~al.(2026{\natexlab{a}})Wang, Bao, Gao, Xu, Tian, Rawat, Ge,
  and Shang]{wang2026vlathinker}
Chaoyang Wang, Wenrui Bao, Sicheng Gao, Bingxin Xu, Yu Tian, Yogesh~S. Rawat,
  Yunhao Ge, and Yuzhang Shang.
\newblock {VLA-Thinker}: Boosting vision-language-action models through
  thinking-with-image reasoning.
\newblock \emph{arXiv preprint arXiv:2603.14523}, 2026{\natexlab{a}}.

\bibitem[Wang et~al.(2026{\natexlab{b}})Wang, Zhang, Liu, Zhang, Cai, Liu, and
  Liu]{wang2026liberox}
Guodong Wang, Chenkai Zhang, Qingjie Liu, Jinjin Zhang, Jiancheng Cai, Junjie
  Liu, and Xinmin Liu.
\newblock {LIBERO-X}: Robustness litmus for vision-language-action models.
\newblock \emph{arXiv preprint arXiv:2602.06556}, 2026{\natexlab{b}}.

\bibitem[Wen et~al.(2024)Wen, Ke, Gu, Wu, Huang, Zhou, Li, Hu, Gao, Xu, Liu,
  Tang, Wang, and Huang]{wen2024complexbench}
Bosi Wen, Pei Ke, Xiaotao Gu, Lindong Wu, Hao Huang, Jinfeng Zhou, Wenchuang
  Li, Binxin Hu, Wendy Gao, Jiaxin Xu, Yiming Liu, Jie Tang, Hongning Wang, and
  Minlie Huang.
\newblock Benchmarking complex instruction-following with multiple constraints
  composition.
\newblock In \emph{Advances in Neural Information Processing Systems}, pages
  137610--137645. Curran Associates, Inc., 2024.

\bibitem[Ye et~al.(2025)Ye, Zhang, Wang, Wang, Zhang, and Zhu]{ye2025vlar1}
Angen Ye, Zeyu Zhang, Boyuan Wang, Xiaofeng Wang, Dapeng Zhang, and Zheng Zhu.
\newblock {VLA-R1}: Enhancing reasoning in vision-language-action models.
\newblock \emph{arXiv preprint arXiv:2510.01623}, 2025.

\bibitem[Yu et~al.(2020)Yu, Quillen, He, Julian, Hausman, Finn, and
  Levine]{yu2020metaworld}
Tianhe Yu, Deirdre Quillen, Zhanpeng He, Ryan Julian, Karol Hausman, Chelsea
  Finn, and Sergey Levine.
\newblock {Meta-World}: A benchmark and evaluation for multi-task and meta
  reinforcement learning.
\newblock In \emph{Proceedings of the Conference on Robot Learning}, pages
  1094--1100. PMLR, 2020.

\bibitem[Zhang et~al.(2025)Zhang, Li, Shen, Cai, Zhang, Chen, Dai, Ji, and
  Yang]{zhang2025vlaarena}
Borong Zhang, Jiahao Li, Jiachen Shen, Yishuai Cai, Yuhao Zhang, Yuanpei Chen,
  Juntao Dai, Jiaming Ji, and Yaodong Yang.
\newblock {VLA-Arena}: An open-source framework for benchmarking
  vision-language-action models.
\newblock \emph{arXiv preprint arXiv:2512.22539}, 2025.

\bibitem[Zhang et~al.(2024)Zhang, Xu, Liu, Yu, Li, Gao, Fei, Yin, Wu, Jiang,
  and Qiu]{zhang2024vlabench}
Shiduo Zhang, Zhe Xu, Peiju Liu, Xiaopeng Yu, Yuan Li, Qinghui Gao, Zhaoye Fei,
  Zhangyue Yin, Zuxuan Wu, Yu-Gang Jiang, and Xipeng Qiu.
\newblock {VLABench}: A large-scale benchmark for language-conditioned robotics
  manipulation with long-horizon reasoning tasks.
\newblock \emph{arXiv preprint arXiv:2412.18194}, 2024.

\bibitem[Zhao et~al.(2026)Zhao, Li, Huang, Ma, Jiang, Jin, Wang, Du, Lin, Ding,
  Xie, Jiang, Yu, Zhang, Huang, Liu, Lin, and Su]{zhao2026instructmove}
Mengao Zhao, Ziang Li, Chaodong Huang, Mengchen Ma, Haoyi Jiang, Yiwei Jin,
  Xinjie Wang, Yun Du, Xuewu Lin, Taojun Ding, Hongyu Xie, Jackson Jiang,
  Chunlei Yu, Kaihua Zhang, Lichao Huang, Liu Liu, Tianwei Lin, and Zhizhong
  Su.
\newblock {InstructMove}: A text-indispensable benchmark for
  instruction-following manipulation.
\newblock \emph{arXiv preprint arXiv:2608.22990}, 2026.

\bibitem[Zhao et~al.(2023)Zhao, Kumar, Levine, and Finn]{zhao2023act}
Tony~Z. Zhao, Vikash Kumar, Sergey Levine, and Chelsea Finn.
\newblock Learning fine-grained bimanual manipulation with low-cost hardware.
\newblock In \emph{Proceedings of Robotics: Science and Systems}, 2023.

\bibitem[Zhou et~al.(2023)Zhou, Lu, Mishra, Brahma, Basu, Luan, Zhou, and
  Hou]{zhou2023ifeval}
Jeffrey Zhou, Tianjian Lu, Swaroop Mishra, Siddhartha Brahma, Sujoy Basu, Yi
  Luan, Denny Zhou, and Le Hou.
\newblock Instruction-following evaluation for large language models.
\newblock \emph{arXiv preprint arXiv:2311.07911}, 2023.

\bibitem[Zhou et~al.(2025)Zhou, Xu, Tie, Chen, Zhang, Chu, Zhou, and
  Sun]{zhou2025liberopro}
Xueyang Zhou, Yangming Xu, Guiyao Tie, Yongchao Chen, Guowen Zhang, Duanfeng
  Chu, Pan Zhou, and Lichao Sun.
\newblock {LIBERO-PRO}: Towards robust and fair evaluation of
  vision-language-action models beyond memorization.
\newblock \emph{arXiv preprint arXiv:2510.03827}, 2025.

\bibitem[Zhu et~al.(2020)Zhu, Wong, Mandlekar, and
  Mart{\'i}n-Mart{\'i}n]{zhu2020robosuite}
Yuke Zhu, Josiah Wong, Ajay Mandlekar, and Roberto Mart{\'i}n-Mart{\'i}n.
\newblock {robosuite}: A modular simulation framework and benchmark for robot
  learning.
\newblock \emph{arXiv preprint arXiv:2009.12293}, 2020.
\newblock Version 1.

\end{thebibliography}

}
\end{document}